\documentclass[manuscript]{acmart}
\AtBeginDocument{%
  }

\setcopyright{acmlicensed}
\copyrightyear{2018}
\acmYear{2018}
\acmDOI{XXXXXXX.XXXXXXX}
\acmConference[Conference acronym 'XX]{Make sure to enter the correct
  conference title from your rights confirmation email}{June 03--05,
  2018}{Woodstock, NY}
\acmISBN{978-1-4503-XXXX-X/2018/06}

\usepackage{caption}   
 
\usepackage{multirow}
\usepackage{colortbl}
\begin{document}

\title{Multi-modal LLMs for Nuanced Analysis of Human Behavior in Virtual Environments}

\author{Betul Dincer}
\email{dincer.b@northeastern.edu}
\affiliation{%
  \institution{Northeastern University}
  \city{Boston}
  \state{Massachusetts}
  \country{USA}
}

\author{Stacy Marsella}
\email{s.marsella@northeastern.edu}
\affiliation{%
  \institution{Northeastern University}
  \city{Boston}
  \state{Massachusetts}
  \country{USA}
}

\renewcommand{\shortauthors}{Dincer et al.}

\begin{abstract}
Studies of human behavior in rich, virtual environments, particularly those concerned with
emotional and behavioral contagion, are typically analyzed through aggregated
measures that discard most of what participants actually did: what they
attended to, how they reacted to their surroundings, and why. To recover that detail at scale, we present a three-stage multimodal LLM framework. In the first stage, the model is given an example analysis written by the researcher, a brief guidance text, and keyframes establishing the setting, and from these the model writes its own analysis prompt: an explicit, human-readable instrument the researcher can inspect and edit. In the second stage, this instrument is applied to every video in the dataset, producing timestamped behavioral analyses of the kind a researcher would write. In the third stage, the analyses are clustered into rich behavioral categories read out of the data rather than fixed in advance. We evaluated the approach on simulated emergency-response videos, treating the
system as a third coder alongside two trained human coders. The system's codes
agreed with the human coders at $\kappa = 0.679$ and $\kappa = 0.609$, against
$\kappa = 0.790$ between the two coders themselves. Additionally, the approach discovered meaningful behavior categories that were not part of the coding system.

\end{abstract}

\begin{teaserfigure}
  \includegraphics[width=\textwidth]{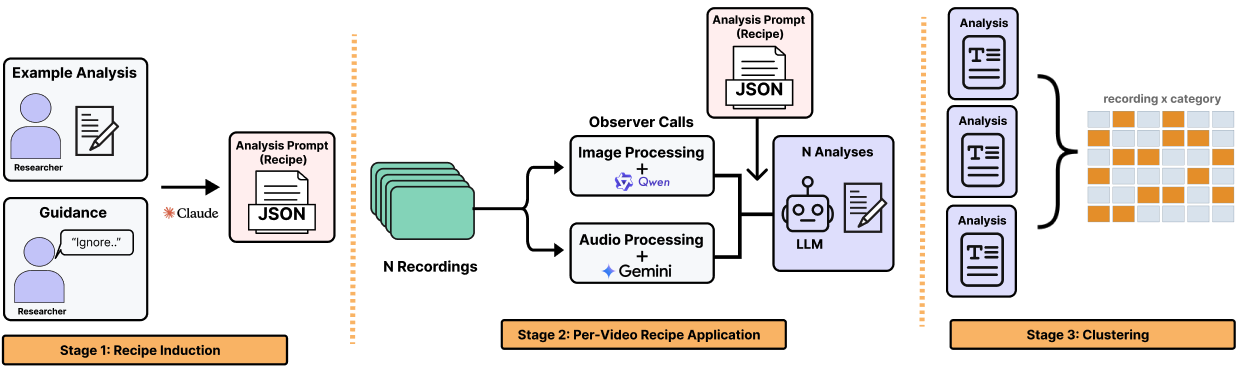}
\caption{An overview of the three stages. In Stage~1, the researcher writes an analysis of a recording and short guidance text; from these the system compiles an \emph{analysis
recipe}, a structured artifact the researcher can read and edit. In Stage~2,
that recipe is applied to every recording in the dataset, with the visual and
audio tracks processed separately and fused on a shared clock, producing one
timestamped analysis per recording. In Stage~3, the resulting analyses are
clustered into behavioral categories read out of the data rather than fixed in
advance.}
\Description{Pipeline diagram of the three stages, flowing left to right,
separated by dotted vertical dividers. Stage 1, Recipe Induction, takes two
researcher-supplied inputs, an example analysis and a guidance document, and
passes them through Claude to a JSON artifact labelled Analysis Prompt
(Recipe). Stage 2, Per-Video Recipe Application, takes a stack of N recordings
and splits it into two parallel branches, image processing with Qwen and audio
processing with Gemini. Both branches rejoin at an LLM that also receives the
recipe, and produce N analyses. Stage 3, Clustering, takes those analyses and
produces a recording-by-category matrix in which filled cells mark which
recordings exhibit which category.}
  \label{fig:teaser}
\end{teaserfigure}

\maketitle

\section{Introduction}

Computer simulated environments have become a standard instrument for studying human behavior in situations that cannot be arranged in the world \cite{103389,bombari2015studying, 10.1007/s10458-022-09589-z, BASAK201870}. Virtual environments were first proposed as a general-purpose research tool in psychology because they offer high experimental control without giving up realism \cite{Blascovich01042002, loomis1999immersive}, and are now established across human–computer interaction and behavioral sciences \cite{fox2009virtual, 10.3389/fnhum.2015.00660}. The method spans a wide range of research communities. It has been used to study behavioral contagion and social influence \cite{KINATEDER2014116, KINATEDER20141649, 10.1098/rsif.2016.0414}, pedestrian way-finding and route choice \cite{VANBEEK2024104650}, emergency evacuation and exit from buildings \cite{KOBES20101}, active-shooter response \cite{zhu2022impact, 10838721}, pro-social and bystander intervention \cite{hortensius2018relation, doi:10.1177/21582440211040076}, moral decision-making under time pressure \cite{10.3389/fnbeh.2014.00426}, evacuation training, preparedness \cite{FENG2018252}, and supply chain decision-making \cite{sterman1989modeling, croson2006behavioral, steckel2004supply, schweitzer2000decision}.

In each of these settings the motivation is the same: the event of interest is impossible to stage in the real world, so the simulation substitutes for it \cite{Blascovich01042002, KINATEDER2014116}. Placing participants in a controlled virtual environment yields a complete, replayable record of what each of them did, under conditions the experimenter has control over. What is extracted from that record, however, is often narrow. Continuous behavior is often reduced to summary values: position over time becomes a categorical outcome such as which option was chosen, whether a goal was reached, which of a small set of behaviors predominated over the session \cite{10838721,FENG2018252, 10.3389/fnbeh.2014.00426}; timing collapses to latencies and totals such as response time and time-to-completion \cite{10.1098/rsif.2016.0414, 10.3389/fnbeh.2014.00426}; interaction with others collapses to rates and densities \cite{10.1098/rsif.2016.0414}; and social behavior is tallied as counts of discrete acts \cite{hortensius2018relation, doi:10.1177/21582440211040076, drury2009cooperation}. The resulting variables are then modeled with logistic regression or analysis of variance to test the effects of the manipulated conditions \cite{10838721, FENG2018252}. This apparatus is well suited to testing whether the manipulated conditions shifted the broad outcomes, and it is how most of these studies establish their central findings.

However, a label assigned to an entire session may leave out the participant's actual engagement with the environment: what they were attending to when a critical event occurred, which of several competing cues they responded to, whether they began one course of action and abandoned it, and how their behavior related to the agents around them from moment to moment. Reviews of the field have criticized this reliance on aggregate constructs in place of individual-level observation~\cite{https://doi.org/10.1155/2019/9267643}. Recovering that detail is possible from the logged record, but a detector has to be written for each behavior of interest before the analysis runs. Watching the recordings and coding them by hand lifts that constraint, since the analyst decides what is worth recording after seeing what happened \cite{LOVREGLIO2022103595}, but it does not scale. Developing a coding scheme, training coders, establishing intercoder reliability, and coding roughly twenty-four hours of video for a single variable has been reported to take four to five months \cite{upadhyay2026audiovideoverbalanalysis}. The first of those steps is also the least constrained: it is a largely subjective process, and the resulting scheme carries the biases and the limited imagination of the researchers who built it \cite{article, pezalla2012researching, khatun2024researcher}. Coding itself is monotonous work in which "it is easy for the coder's mind to drift" \cite{doi:10.1177/1609406919899220}, and reliability and fatigue are persistent threats to validity \cite{krippendorff2019content}. The bottleneck is well recognized in HCI, where manual qualitative coding has repeatedly been identified as the limiting step in analyzing large behavioral corpora \cite{10.1145/3173574.3173922}. For a study with hundreds or thousands of participants, close analysis of the recordings is therefore not merely expensive but infeasible, a process that is slow, subjective, and prone to error, and that in practice simply does not get done.

We developed a three-stage LLM pipeline. In the first stage, the researcher
demonstrates a good analysis and adds a guidance text, along with an example
video. From these inputs, the system extracts a reusable analysis recipe: a set of
rubric dimensions, each carrying a name, a description, the observable cues
that signal it, and the range of values it typically takes, together with a
summary of the setting, a list of trigger phrases for a second verification pass, the timestamp convention and output structure implied by
the researcher's example, and a style guide capturing their voice, tense, and
level of descriptive detail. In the second stage, the analysis recipe from Stage~1 is applied to each participant's recording. The video is sampled and reduced to a subset of
frames, which are passed in overlapping windows to a free local observer model.
That model describes the frames in relation to the analysis recipe and produces
timestamped observations. A frontier model then composes those observations,
together with a parallel audio timeline, into a complete analysis in the
researcher's voice. In the third stage, the system classifies participants by the patterns their analyses describe, surfacing the recurring behavioral patterns across the study and allowing the researcher move from individual sessions to the distribution of behavior across conditions.  

We evaluate the method on 50 recordings from a behavioral contagion study, in
which 50 participants were placed in a Unity environment under competing
social and informational cues. Two trained coders independently analyzed the recordings using a nine-field
behavioral codebook developed for the study, and we compare the system's output
against their coding, reporting reliability between the system and each coder
alongside reliability between the coders themselves. We further examine whether Stage~3 captured the codebook
fields in addition to meaningful new behavioral categories. Our contributions are:
\begin{enumerate}
    \item A method that induces an editable analysis recipe from a worked example and a guidance text. The recipe is a readable artifact that makes the criteria explicit, and the researcher can inspect, correct, and re-run it.
    \item A per-recording application of recipe that produces one timestamped behavioral analysis per participant at low cost, with the bulk of the frames read by a local model and a single frontier call per recording.
    \item An evaluation on 50 recordings from a behavioral contagion study,
comparing the system's codes against those of two trained coders on a
nine-field behavioral codebook, reporting reliability between the system and
each coder alongside reliability between the coders themselves, and examining
where they diverge.
    \item Insights into the behavioral categories the pipeline discovers by
    extracting recurring patterns across the analyses.
\end{enumerate}

In particular, our results surface two findings: that the dimensions the
researcher chose to code re-emerge from an inductive pass over the analyses,
without the codebook being supplied; and that clustering also reveals
behavioral categories that were not part of the coding system, while the
analyses themselves remain in substantial agreement with the human coding, at
$\kappa = 0.679$ and $\kappa = 0.609$ against the two coders, against
$\kappa = 0.790$ between the coders themselves.

\section{Related Work}

Our work sits at the intersection of two lines of research. We first review the
use of large language models as instruments for qualitative analysis, and then
turn to long-form video understanding, where the technical means for analyzing
recordings at scale have been developed but for a different task.

\subsection{LLMs for Qualitative Analysis}

A rapidly growing body of work asks whether large language models can perform the interpretive labor of qualitative analysis, and under what conditions researchers should let them. The dominant pattern is human-in-the-loop assistance on text. Systems have been built to support collaborative inductive coding with LLM-generated code suggestions and consensus tooling~\cite{gao2024collabcoder}, to scaffold beginning coders with human-interpretable theme rationales~\cite{overney2024sensemate}, and to synthesize inspectable pattern rules from a researcher's own annotations that the researcher can then correct, split, and merge~\cite{gebreegziabher2023patat}. A related line induces high-level concepts defined by explicit natural-language inclusion criteria rather than opaque keyword clusters~\cite{lam2024lloom}. Where the codebook already exists, LLMs have been used deductively: Xiao et al.~\cite{xiao2023codebook} pair an expert-developed codebook with GPT-3 and report per-construct agreement with expert coders, and Dunivin~\cite{dunivin2025scaling} shows that chain-of-thought prompting, together with rewriting code definitions for machines, reaches human-level agreement on most codes in a coding task. 
Two things are consistent across this literature. First, it is almost entirely textual: interviews, transcripts, and social media posts. Qualitative analysis of video with LLMs exists only as small exploratory studies, typically keyframes drawn from a few dozen short clips and evaluated against a pair of coders~\cite{liu2024videocontent, liu2025abstractconcepts}. Second, where these systems do expose an artifact for the researcher to control, such as a codebook, a rule set, a set of concept criteria that artifact is either supplied in advance or accumulated during coding, and it governs the assignment of labels to text spans.

Our work extends this lineage in both respects. First, the source is video
rather than text. In simulation studies the recording is the primary record of
what a participant did: their movement, what they looked at, and when they
acted are visible nowhere else, and reducing a session to a transcript would
discard most of it. Second, while we automate the extraction of the analysis
recipe, we keep every part of it editable, so the researcher stays in the loop.
The recipe is not supplied in advance or accumulated during coding but written
by the system and handed back as a plain-text artifact the researcher reads, corrects, and
re-runs, so that the analysis recipe rather than the prompt text becomes the point of
human control.

\subsection{Video Understanding and Dense Captioning}

The technical problem of producing timestamped textual descriptions of long
recordings has been studied for nearly a decade under the heading of dense video
captioning (DVC), introduced by Krishna et al.~\cite{krishna2017dense} and
canonically decomposed into feature extraction, temporal event localization, and
caption generation~\cite{qasim2025dvcsurvey}. Early systems localized event
proposals and then described them with recurrent or masked-transformer decoders
\cite{zhou2018masked, wang2018bidirectional}; later work collapsed the two
stages into parallel or sequence-to-sequence decoding
\cite{wang2021pdvc, yang2023vid2seq}. The rise of multimodal large language
models has shifted the field away from task-specific training. Because DVC
annotations are expensive and therefore scarce, recent pipelines instead chunk a
video into fixed intervals, caption each chunk with an off-the-shelf MLLM, and
use additional model calls as context providers and verifiers to suppress
hallucination~\cite{wu2025videonarrator}. A parallel line of work attacks
the length problem directly. Since context windows bound how many frames a model
can see, systems either compress the timeline hierarchically, captioning short
clips and recursively summarizing them into segment- and video-level
descriptions~\cite{islam2024videorecap}, or select a small budget of frames
adaptively rather than uniformly, using LLM agents that reason about which
frames to request~\cite{jeoung2024avua, wang2024videoagent}. Others push in the opposite direction, arguing that coarse sampling erases exactly the fine-grained changes that matter and proposing frame-level, progress-aware captions that distinguish adjacent frames and avoid asserting progression the pixels do not show~\cite{xue2025progresscaptioner}.

These developments supply much of the core machinery our pipeline can build on:
low-cost frame budgets, chunked captioning with timestamps, audio-visual
fusion, and verification passes as a structural defense against hallucination.
Behavioral analysis of a video, however, requires more than a neutral
description of a recording. It requires that the description be mapped onto
criteria the researcher has defined, expressed in a vocabulary the researcher
has chosen, and organized so that the important aspects of the participant data
are brought forward and everything else is suppressed. Our method supplies that mapping, combining dense captioning techniques with structured prompt engineering that specifies what to look for and how to report it.

\section{System Overview}

This section introduces the technical approach of our work, illustrating how
Stage~1 turns the researcher's inputs (a good analysis, a guidance text, and
keyframes from an example video) into an analytic instrument, how Stage~2
applies that instrument across a study's videos, and how Stage~3 explores the
resulting descriptions for behavioral patterns common across participants. The pipeline requires no training, fine-tuning, or labeled data. The prompts
for each stage are given in Appendix~\ref{sec:prompts}.

\subsection{Stage 1: Recipe Induction}

\begin{figure*}[t]
  \centering
  \includegraphics[width=0.6\textwidth]{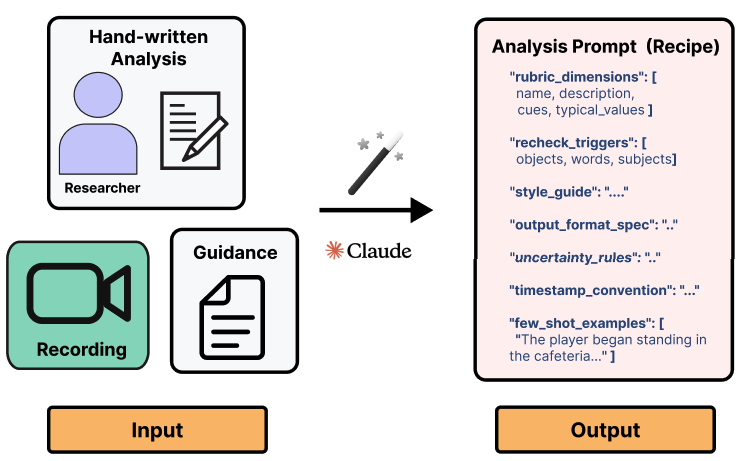}
  \caption{Stage~1 induces the analysis recipe from a researcher's demonstration. The
researcher supplies a hand-written analysis, a representative video, and a
guidance document (left). Two model calls compile these into the recipe
(right): a set of rubric dimensions, each with a description, the cues by
which it is recognized, and examples of the values it can take; a list of
verification targets; and the style, formatting, timestamp, and uncertainty
conventions extracted from the example.}
\Description{Diagram of the Stage 1 inputs and output, arranged left to right.
The input group holds three items: a hand-written analysis by the researcher, a
recording, and a guidance document. An arrow through Claude leads to the output,
a JSON artifact labelled Analysis Prompt (Recipe) whose keys are listed:
rubric_dimensions, each holding a name, description, cues, and typical_values;
recheck_triggers, holding objects, words, and subjects; style_guide;
output_format_spec; uncertainty_rules; timestamp_convention; and
few_shot_examples, holding an example analysis that begins ``The player began
standing in the cafeteria''.}
  \label{fig:stage1}
\end{figure*}

We did not require the researcher to sit down and enumerate the dimensions they
cared about in a recording. An analysis they have already written carries those
dimensions implicitly: it reports the events they think worth reporting, and argues for the conclusions they reach. Stage~1
began from that idea: we give the system a worked example and let it
reverse-engineer the criteria the analysis followed. However, a worked example shows what to look for, but not what to ignore. Anything
constant across every recording, and unimportant to the researcher, would
simply be omitted from the analysis. Stage~1 therefore also accepts a guidance
text, in which the researcher states what matters most, what to ignore, and how
uncertainty should be handled and marked in the writing. From the worked analysis and the guidance, the system
compiles an \emph{analysis recipe}: a structured, human-readable artifact that
makes the criteria explicit. The recipe is what the researcher reads and edits,
and it is applied unchanged to every recording in the study.
Figure~\ref{fig:stage1} shows the inputs and the resulting artifact.

Formally, a study is a pair $(u, E)$: a guidance document $u$ and a
set of worked example analyses $E = \{e_1, \dots, e_M\}$. Together with one or
more representative videos $V_{\mathrm{rep}}$, Stage~1 realizes a map
\begin{equation}
\Psi : (V_{\mathrm{rep}},\, u,\, E) \longmapsto R,
\end{equation}
run once per study, where $R$ (Recipe) is the analysis prompt. Stage~2 then applies $R$ to each
recording independently. A researcher may supply several examples where different sessions exercise different parts of the analysis; in our deployment a carefully selected single example was enough, because the chosen session covered every dimension the researcher cared about. Not every session would have been sufficient.

The representative videos serve a single purpose: letting the model see what
the environment looks like. The rubric itself is induced from text, the
examples and the guidance, so only a coarse visual impression is needed. For
that purpose Stage~1 selects a bounded number of frames, retaining those that
differ most from their neighbors. Stage~1's visual cost is therefore constant in video
length.

The map $\Psi$ is realized by two model calls (Claude Opus 4.8.) with disjoint responsibilities:
one extracts \emph{what} the researcher judges, the other \emph{how} they write.
The first is conditioned on the retained frames $F_1$, the guidance $u$, and the examples $E$, and emits a fixed JSON schema whose
principal content is a set of rubric dimensions
$\delta = \{\delta_1, \dots, \delta_n\}$, each a four-tuple
\begin{equation}
\delta_j = \big(\textsc{name}_j,\ \textsc{description}_j,\ \mathbf{c}_j,\ \mathbf{v}_j\big),
\end{equation}
in which $\mathbf{c}_j$ are the concrete cues by which the dimension is
recognized and $\mathbf{v}_j$ the values it can take. The values are induced
from the example and are not a closed set to choose from. They are guidance on
what kind of values can be assigned to a dimension. The same call extracts a \textsc{setting} summary of the environment. The
uncertainty policy $\upsilon$ is taken from the guidance where one is provided,
and otherwise defaults to the domain-independent policy embedded in the system.

Naming an entity in the prompt increases the chance of the LLM
hallucinating it ~\cite{li2023evaluating}. Stage~1 therefore turns the objects named in
the recipe prompt into \emph{verification targets}
$\mathcal{T} = \{\tau_1, \dots, \tau_m\}$, each given as a few lowercase
synonyms. When an observation mentions one, the frames around it are
re-examined in Stage~2 without the analysis prompt, as a bare question about
whether the entity is present, described in Section~\ref{sec:stage2}.

We also wanted the analyses written in Stage~2 to read the way the researcher
would have written them, so that it is easy to see when an analysis has drifted from
the researcher's own analyses. A second model call therefore produces a compact prose style guide
$s$: point of view and tense, paragraph structure, level of granularity, and
any required opening and closing conventions, such as briefly summarizing at
the end of the analysis what mattered in that recording.

The two calls are then assembled into the analysis prompt, or recipe,
\begin{equation}
R = \big(u,\ \textsc{setting},\ \delta,\ s,\ \mathcal{T},\ \upsilon,\ E\big),
\end{equation}

\subsection{Stage 2: Per-Video Recipe Application}\label{sec:stage2}

A language model cannot watch a recording the way a person does \cite{imam2025can}. The recording must first be converted into a
discrete record the model can read: an ordered set of timestamped stills together with a timestamped, textual account of
what is audible. Native omni-modal models that ingest video and audio directly do exist \cite{xu2025qwen3, yao2026survey}, but converting each
modality to text before synthesis remains common practice \cite{wu2025videonarrator}, and it is the route we take, because it gives us control
over what the model sees at each step and over how the visual and audio records are combined in the final analysis. For Stage~2 we therefore implement our own frame-selection procedure. A study can hold hundreds or thousands of recordings, and within any one of them most moments carry nothing the analysis needs. Passing every frame to a model would make the stage expensive in proportion to the footage rather than to what happens in it, so we developed a method to process frames and audio efficiently into analysis.

\begin{figure*}[t]
  \centering
  \includegraphics[width=0.7\textwidth]{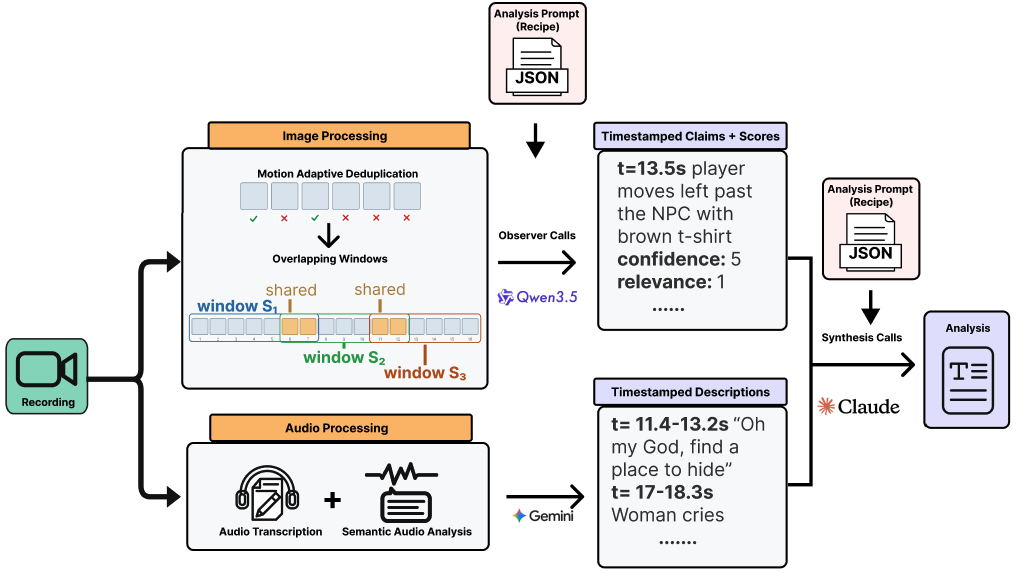}
  \caption{Stage~2 applies the recipe to a single recording. The video is
  sampled at 4\,Hz, thinned by motion-adaptive deduplication, and divided into
  overlapping windows, each read by one call to a locally hosted vision model
  that returns timestamped claims with confidence and relevance scores. The
  audio track is transcribed separately into a timestamped account of speech
  and non-speech events. Both records, together with the recipe $R$ and four
  grounding keyframes, are composed by a single synthesis call into one
  timestamped analysis in the researcher's voice.}
\Description{Pipeline diagram of Stage 2, flowing left to right from a single
recording that splits into two parallel paths. The upper path, Image
Processing, shows motion-adaptive deduplication as a row of six frames with
ticks and crosses marking which are kept, then a strip of retained frames
divided into three overlapping windows, S1, S2, and S3, with the frames shared
between adjacent windows marked. Observer calls to Qwen3.5 turn these into
timestamped claims with scores, one shown reading ``t=13.5s player moves left
past the NPC with brown t-shirt, confidence 5, relevance 1''. The lower path,
Audio Processing, combines audio transcription and semantic audio analysis
through Gemini into timestamped descriptions, two shown reading ``t=11.4 to
13.2s, Oh my God, find a place to hide'' and ``t=17 to 18.3s, woman cries''.
The recipe reaches the observer calls from above, and a second copy reaches the
synthesis call. Both records converge on that synthesis call, running Claude,
which outputs a single analysis document.}
  \label{fig:stage2}
\end{figure*}

Stage~2  realizes the following,
\begin{equation}
\Omega : (V,\, R) \longmapsto y,
\end{equation}
run once per recording $V$ of duration $T$, where $y$ is the written analysis.
Every recording in the study is processed with the same recipe $R$. Figure~\ref{fig:stage2} shows the summary of Stage 2 multi-modal processing of videos.

Stage~2 divides the work between two kinds of model calls. The visual record is
read by many \emph{observer} calls to a small, locally hosted vision model
(Qwen3.5-9B served through Ollama), each seeing a short window of frames and
returning short factual claims. The audio track is transcribed separately by a
fast hosted model (Gemini 3.1 Flash Lite) into a timestamped account of speech
and non-speech events. Those two records are then composed by a single
\emph{synthesis} call to a frontier reasoning model (Claude Opus 4.8), which
writes the analysis in the researcher's voice. The bulk of the pixels are
therefore read on local hardware at no per-token cost, while the one expensive
call sees text and a handful of frames for context.  

Both kinds of call are conditioned on the recipe, but on different parts of it.
The observers receive the guidance, setting summary, and rubric dimensions, so that a window of frames is described in terms of
the dimensions that matter, but nothing about how the finished analysis should
read. The synthesis call receives those components and, in addition, the style
guide, the output-format specification, the uncertainty rules, and the
researcher's example. The verification targets reach neither prompt
and are used to route claims for re-checking. Table~\ref{tab:recipe-routing} shows which components of the recipe R reach which call.

\begin{table}[t]
  \caption{Where each component of the recipe $R$ is used in Stage~2. The
  observer sees only what it needs to recognize rubric-relevant events; the
  style guide, format specification, and worked examples reach the synthesizer
  alone, and the verification targets are used for routing rather than being
  shown to any model.}
  \label{tab:recipe-routing}
  \small
  \begin{tabular}{@{}lccc@{}}
    \toprule
    Recipe component (R) & Observer & Synthesis & Re-check \\
    \midrule
    Guidance $u$                  & $\bullet$ & $\bullet$ &           \\
    Setting summary               & $\bullet$ & $\bullet$ &           \\
    Rubric dimensions $\delta$    & $\bullet$ & $\bullet$ &           \\
    Style guide $s$               &           & $\bullet$ &           \\
    Output-format specification   &           & $\bullet$ &           \\
    Uncertainty policy $\upsilon$ &           & $\bullet$ &           \\
    Worked examples $E$           &           & $\bullet$ &           \\
    Verification targets $\mathcal{T}$ &      &           & $\bullet$ \\
    \bottomrule
  \end{tabular}
  \Description{A table with four columns listing the components of the analysis
  recipe and marking which of the three Stage 2 components consumes each. The
  guidance, setting summary, and rubric dimensions are used by both the
  observer and the synthesizer. The style guide, output-format specification,
  uncertainty policy, and worked examples are used only by the synthesizer. The
  verification targets are used only by re-check routing.}
\end{table}

\subsubsection{Image Processing and Observer Calls}

Selecting keyframes by thresholding a mean-absolute-difference metric between
frames is a long-standing technique in video segmentation and
summarization~\cite{zhang1993partitioning, qasim2025dvcsurvey}, and recent
training-free pipelines apply it to reduce the frames a multimodal model must
read~\cite{jeoung2024avua, wang2024videoagent}. We adopt a similar approach to
limit how many frames reach the observer model.

The recording is sampled at a fixed rate $f = 4\,\mathrm{Hz}$ in a single
decoder pass, and the $i$-th frame is labelled with the cadence timestamp
$t_i = i/f$. Each frame is reduced to a $32 \times 32$ grayscale
signature $g_i$, and its motion score is the mean absolute difference between
that signature and the signature of the last frame that was kept,
\begin{equation}
d_i = \frac{1}{32^2} \sum_{p} \big| g_i[p] - g_{\kappa(i)}[p] \big| ,
\end{equation}
where $\kappa(i)$ is the index of the most recently kept frame. Comparing
against the last kept frame rather than the immediately preceding one makes the
score cumulative: while nothing is being kept, $\kappa(i)$ stays fixed and the
differences of a slow movement accumulate until they cross the threshold, at
which point a frame is taken. Frame $i$ is then kept if any of three conditions
holds,
\begin{equation}
\mathrm{keep}(i) \;=\;
\underbrace{\big[\, d_i \geq \theta_{\mathrm{drop}} \,\big]}_{\text{the view changed}}
\;\vee\;
\underbrace{\big[\, t_i - t_{\kappa(i)} \geq G \,\big]}_{\text{gap floor}}
\;\vee\;
\underbrace{\big[\, \mathrm{keep}(i{-}1) \wedge d_{i-1} \geq \theta_{\mathrm{burst}} \,\big]}_{\text{burst carry}} .
\end{equation}
The first condition keeps a frame when the view has changed appreciably
($\theta_{\mathrm{drop}} = 0.02$); the second keeps one whenever two seconds
have passed since the last, so a brief event cannot pass unrecorded inside a
long static stretch; the third keeps the frame immediately following any large
change ($\theta_{\mathrm{burst}} = 0.06$), so that rapid movement is
represented by at least two frames rather than one. A frame kept only by the
gap floor, where the view had not changed but the two-second limit had expired,
is recorded in a \emph{thin coverage} set $\Theta$. Those timestamps reach the
writer with an instruction to hedge any claim falling within them, so a
sparsely sampled span is marked as such rather than narrated with the
confidence of a densely covered one.

Partitioning a recording into short segments, describing each, and composing
the results is an established structure for captioning long
video~\cite{zhang2025gpas, chu2025scenegraph, zhou2024streaming}. We adopt it
for two reasons: it bounds what any one call must read, and it lets each
window be described at a granularity a single pass over the whole recording
would lose. Hence, the retained frames are divided into consecutive blocks, and each
block is extended by one frame at either end to form an overlapping window,
\begin{equation}
S_m = \big\{\, f_i \in \hat{F} \;:\; (m{-}1)w - 1 \;<\; i \;\leq\; mw + 1\,\big\},
\qquad m = 1, \dots, \lceil k / w \rceil,
\end{equation}
with $k = |\hat{F}|$ and indices clipped to $[1, k]$. The blocks fix how many
windows there are and the extension fixes how large each one is. Each observer receives, ahead of its frames, a short
\emph{running state} (a summary of at most forty words written by the observer
of the preceding window) and must in turn produce one for its successor. The carry must be entailed by its own window's frames and may not restate
earlier ones, so what passes between windows is a Markov state rather than an
accumulating history. This keeps context bounded and stops an early misreading
from propagating through every window that follows.

Every observation carries two self-reported five-point scores: confidence that
the claim is visible, and relevance to the rubric. A claim is flagged for
re-checking if it mentions a verification target $\mathcal{T}$, if its
relevance is high, or if its confidence is low, subject to a budget
proportional to recording length. The flagged moment is re-sampled at up to
8\,Hz, bypassing the retention rule, so a brief event falling between kept
frames becomes visible. The frames are put to the model with the single claim
under examination and nothing else: no rubric, no other observations, since
restating what the study is looking for invites the model to reproduce the
claim it is meant to test.

\subsubsection{Audio Processing}
The audio track is analyzed concurrently, on a background thread while the
observers read frames. It is extracted to mono 16\,kHz and submitted to Gemini
3.1 Flash Lite, which ingests the waveform directly and returns transcription,
speaker attribution, non-speech sound identification, and timestamps in one
pass. A schema forces every event into four fields: a start, an optional end, a type
(speech or sound), and a description. The description quotes spoken words and names the speaker, or identifies the sound. Sustained
events receive a span, instantaneous ones a
point. Frame and audio timestamps share one clock, and the writer is told that
audio times are exact while frame times land on the sampling cadence.

\subsubsection{Synthesis Call}
Synthesis is a single call to a frontier model. Its system prefix is the recipe
$R$ in full, except for the verification targets; Table~\ref{tab:recipe-routing}
shows which components of $R$ reach the observers, the synthesizer, and re-check
routing. Its user message is the recording's duration, the
per-window observations produced by the local observer model, rendered in time
order with their confidence and relevance markers; the thin-coverage instruction
where $\Theta$ is non-empty; and a small set of grounding keyframes interleaved
with the audio events by timestamp, so that a spoken instruction sits among the
frames it spans. The writer is required to ground every claim in the supplied
observations. It returns one flowing timestamped paragraph in the researcher's voice. The cost of this stage is bounded because the frontier model does not see every
frame. It sees the local observer model's descriptions of what happened in each
frame in relation to the rubric, together with a subset of frames selected by motion
scores, the intent being to give the synthesis model more context about the
environment in which the study took place.

\subsection{Stage 3: Clustering} \label{sec:stage3}
Once Stage~2 has turned each recording into text, the behavior in a study is
available as a set of written descriptions, and finding recurring patterns in
such a dataset is a task language models perform
readily~\cite{prescott2024comparing, pham2024topicgpt,Nguyen-Trung06032026,info:doi/10.2196/64447, bermejo2025llms}. Stage~3 uses that
ability to induce behavioral categories from the analyses themselves,
categories that group participants by the shape of what they did rather than
by outcome alone. The stage is deliberately blind: it receives the analyses
and their identifiers and nothing else, no guidance, no rubric, and no worked
examples. It returns, in a single call, a set of categories grounded in what
those texts say, each carrying a title, a one-sentence definition, the full
list of recordings exhibiting it, and up to two quotations tagged
with the recording they came from.
 
Several constraints are imposed on the call. A category must appear in at least
two recordings; categories holding for nearly every recording are skipped, since
they describe the setting rather than distinguishing anything within it; a
recording may belong to several categories, so nothing is forced into a single
bucket; the number of categories is whatever the data supports rather than a
target. We include the prompt in Table~\ref{tab:stage3}, lightly abridged.
 
\begin{table}[h]
\centering
\small
\begin{tabular}{p{0.95\columnwidth}}
\toprule
\textbf{Prompt for Inductive Clustering} \\
\midrule
You are a qualitative researcher finding pattern on a
set of written descriptions, each labeled with an ID. Read the whole dataset and report the
patterns actually in it: recurring behaviors, situations, sequences, or ways
things unfold that show up across multiple descriptions.

\medskip
Rules:

--- Derive every category ONLY from what recurs in these texts. Do not impose
any external framework, theory, or expected set of dimensions.

--- Every category must describe WHAT THE SUBJECT DID: their behavior,
decisions, movements, or responses. Do NOT create categories describing fixed
properties of the environment.

--- Where a pattern involves a spoken instruction or external event, define the
category by HOW THE SUBJECT RESPONDED to it.

--- A description may belong to SEVERAL categories. Do not force each one into
a single bucket.

--- Report as many categories as the corpus genuinely supports.

--- A category must appear in at least TWO descriptions.  

--- For each category give a short title, a one-sentence definition grounded in
what the texts say, every ID that exhibits it, and AT MOST TWO verbatim quotes
(25 words or fewer) with the ID they came from. Never invent an ID or a quote.
 \\
\bottomrule
\end{tabular}
\caption{Prompt used in Stage 3 to induce behavioral categories from the
written analyses. The stage receives only the analyses and their identifiers.}
\label{tab:stage3}
\end{table}
\section{Procedure}

We evaluate the method on recordings from the behavioral contagion study of
Kapadia et al.~\cite{10838721}, which placed participants as a student in a
Unity first-person simulation of a school shooting scenario\footnote{The original authors gave us access to the data and
the Unity environment.}. The study is a 3x3x3 between-subjects design with 3 alternative NPC behaviors of run, hide, or mixed, 3 proximal
information alternatives of a student NPC shouting run, hide, or none, and 3 public address announcements of run, hide, or none. The recording is from the participant's perspective. Participants began in the cafeteria. Nine seconds in,
a shooter NPC began firing; two seconds later the 37 NPCs began to move according
to their assigned condition and a nearby student shouted the proximal cue, and
at sixteen seconds a public address announcement played. 

At a high level, one can characterize the behavior as whether participants evacuated the building or hid and how that varied across condition of NPCs running, hiding or mixed and various announcements. However, at finer grain there may be considerable variation. Was the participant observing the student NPCs as they left the cafeteria to head out of the building? Did a participant begin to leave the cafeteria before the student NPCs or before the shooting began? Similarly, was a participant already on their way out when the announcement played or did their behavior vary over time. Such finer grain, temporal analysis of the participant's sequential behavior reveals differences in what participants did and in the conditions under which they did it, which an aggregate outcome does not distinguish. This is exactly where our framework helps. It
watches each video, listens to the environment, and reasons over what each
participant did, something which is not feasible for human annotators in studies with many hundreds of videos, as was the case in the original study's 27 conditions.

\subsection{Study Configuration} 

We randomly down-selected 50 video recordings from different conditions in the
original study. One recording was set aside as the demonstration: the
researcher watched it and wrote a detailed narrative of what the participant
did, together with an analysis of how the participant reacted to the cues in
the environment. Stage~1 was run once on these inputs, producing a recipe with 15 rubric
dimensions. That recipe was then applied to all recordings in Stage~2, and the
resulting analyses were clustered in Stage~3. All analyses were run on an
NVIDIA GeForce RTX 3090. Appendix~\ref{sec:runstats} reports cost, runtime,
and frame counts for the study.

\subsection{Codebook Design and Coding}

The system's output is a narrative of what happened in the videos: it states what the participant did, how they reacted to the cues around them, and what appeared to shape their behavior. To test how far those claims agree with expert judgment on the same recordings, we built a codebook of nine fields, each turning one kind of claim into a question a coder can answer from the clip. 
The fields follow the three kinds of claim the system makes. The first group asks about the social cue. Three fields ask to what extent the participant was affected by the behavior of the NPCs around them: whether the NPC crowd's departure from the cafeteria was ever in view, whether the participant left with them, after them, or stayed, and whether they followed the crowd in the corridor, took their own route, or showed a mixture of the two. The second asks about the spoken cues. Two fields ask how the proximal and distal messages affected the participant's behavior: for the proximal shout and for the PA announcement, the coder judges whether the participant was already doing what the cue asked (hiding or evacuating) when it played, changed strategy after it, or disregarded the message. The remaining fields turn from the cues to the response. They ask what the participant was doing: whether they hid at any point, whether they committed to evacuating, committed to sheltering, or switched between the two, and whether they left the building alongside NPCs, alone, or not at all. A last field records whether casualties on the ground came into view at a distance or at close range, which bears on how far the participant was exposed to the emotional content of the scene. Every field carries an \textsc{uncertain} value so an ambiguous record can be recorded as such. 

Two HCI researchers were trained on the codebook and independently watched all
50 recordings, coding each one blind to the system's output. The same questions
were then put to a separate model, Claude Opus 4.8, as follows. The researcher's codebook document is transcribed into a JSON structure in which
each field carries an id, a name, the spreadsheet column it writes to, its
measurement type (binary, nominal, ordinal), the question as the researcher
phrased it, and a map of allowed values to their definitions. The same JSON is
compiled into an output schema that constrains generation: for every field the
model must emit an object of the form \texttt{\{value, reasoning\}}. The coding pass runs after
narrative synthesis and receives only three things: the rendered codebook, the
written analysis of that video, and a small set of grounding keyframes. For each
of the nine fields it returns one permitted value plus a one-to-three sentence
justification, written to a row in the researcher's exact column order.

\section{Study Results}

\subsection{Intercoder Reliability}
This section examines where the three coders agree and where they diverge. Throughout, we note where our method recovers aspects of participants' behavior that other methods of data processing would miss, especially if they cannot see what the recording shows. These dimensions could in principle be recovered by logging everything: object locations, NPC positions, player position and rotation, with a separate algorithm written for each behavior of interest. That is possible in principle, but each algorithm has to be written for one study, one environment, and one definition of the behavior, and rewritten when any of those change. And critically, all those dimensions would have to be known a priori, before the study was run. Our method makes these dimensions recoverable with a domain-independent tool, using the increasing capabilities of multimodal LLMs.

Table~\ref{tab:reliability} reports reliability for all three pairs of raters
across the nine fields, treating the system as a third coder rather than as a
candidate measured against a key: the two human coders agree with each other on
88.0\% of judgments ($\kappa = 0.790$), the system with coder~1 on 80.4\%
($\kappa = 0.679$) and with coder~2 on 76.9\% ($\kappa = 0.609$). Percent agreement should be read against the code distributions in
Table~\ref{tab:codebook}. Values of $\kappa$ between 0.61 and 0.80 are
conventionally read as substantial~\cite{landis1977measurement}.

The system is most reliable on \textsc{building\_exit\_with\_npcs}
($\kappa = 0.876$ and $0.815$ against the two coders), which asks whether the participant crossed
the building exit alongside NPCs, alone, or not at all. This field is important
for behavioral research as part of the question of whether participants
followed the crowd, recording not only that a participant evacuated but also
who was beside them when they did. \textsc{cafeteria\_exit\_with\_npcs} asks a
similar question at the other end of the session and scores lower ($\kappa = 0.678$ and $0.655$), and
\textsc{followed\_npcs\_in\_corridor}, which asks whether the participant
followed the crowd, took their own route, or did some of both, is the lowest of
the three ($\kappa = 0.607$ and $0.522$). On that field the human coders reached
86.0\% agreement. Examining the disagreements, we found that most of them fell
on the \textsc{mixed} value, which is the hardest of the three to judge: it
requires deciding that a participant neither followed nor moved independently
but did some of each, a call the coders themselves found difficult. On
\textsc{cafeteria\_exit\_with\_npcs}, the disagreements had a different source.
The coders agreed with each other on 94.0\% of that field, but the synthesis
model sometimes omitted what the NPCs around the participant were doing, even
though the observer had narrated NPCs in the frame. In other analyses it
treated NPCs running in the corridor as NPCs exiting the cafeteria door, which
was then coded as the participant following them out.

Intuitively, \textsc{hid} ($\kappa = 0.667$ and $0.513$) can occur in two
ways. The first, relocating into another room, is straightforward from
coordinates and could also be recovered by traditional methods. The second requires more sophisticated reasoning about the situation the participant is in. Dropping into a crouch behind
cover is hiding, while the same crouch in the middle of an open floor is not,
so two participants at different coordinates in the same posture may be doing
opposite things, and intuition plays a role in deciding whether the participant
hid. The coders themselves agreed on 88.0\% of this field, and that the system
comes within four points of them suggests it applies an intuition of hiding
much as they do. \textsc{encountered\_casualties} ($\kappa = 0.628$ and $0.593$) differs from the other fields in asking not what the participant
did but what they were exposed to, distinguishing casualties seen at a distance
from those passed close by. The codebook includes it on the reasoning that
seeing bodies and blood may affect a participant emotionally and shape how they
evacuate.

The fields \textsc{followed\_proximal} ($\kappa = 0.596$ and $0.520$),
\textsc{followed\_pa} ($\kappa = 0.713$ and $0.625$), and
\textsc{strategy\_switch} ($\kappa = 0.692$ and $0.549$) ask a common question:
whether the participant followed the information presented to them, and whether
they stuck with that strategy or changed it. These require temporal reasoning
over what the participant was doing and how their decisions were affected. A
participant who is already on their way out cannot be said to have followed a
PA announcement carrying the same message, and one who is already hiding when
the shout comes cannot have their behavior attributed to it. These are among the
hardest judgments in the codebook for the coders as well: they reached
$\kappa = 0.605$ on \textsc{followed\_proximal}, $0.737$ on
\textsc{followed\_pa}, and $0.744$ on \textsc{strategy\_switch}, and
\textsc{followed\_proximal} is their weakest result anywhere.
\textsc{strategy\_switch} is harder than the other two, since the system has to
reason over a change in the participant's behavior across the session rather
than a single response to a cue, and it still reaches $\kappa = 0.692$ and $0.549$ against the two coders.

\begin{table*}[t]
\caption{The nine codebook fields and the distribution of codes across the
50 recordings. Counts are coder~1's codes; values the coders never assigned
are shown as zero. The distributions bear on how the reliability figures in
Table~\ref{tab:reliability} should be read, since chance agreement rises as a
field's codes concentrate on one value.}
\label{tab:codebook}
\centering
\scriptsize
\setlength{\tabcolsep}{3pt}
\renewcommand{\arraystretch}{1.25}
\begin{tabular}{%
  |>{\raggedright\arraybackslash}p{32pt}%
  |>{\raggedright\arraybackslash}p{92pt}%
  |>{\raggedright\arraybackslash}p{150pt}%
  |>{\raggedright\arraybackslash}p{150pt}|}
\hline
\rowcolor[gray]{0.88}
\textbf{Code Type} & \textbf{Code Name} & \textbf{Question} &
\textbf{Values ($n$ of 50)} \\
\hline
\multirow{3}{=}{Social cue}
 & (S2) saw\_\allowbreak crowd\_\allowbreak leave
 & Did the player see the NPC crowd leaving the cafeteria?
 & `Yes' 20, `No' 30, `Uncertain' 0 \\
\cline{2-4}
 & (S3) cafeteria\_\allowbreak exit\_\allowbreak with\_\allowbreak npcs
 & How did the player respond to the NPC crowd leaving the cafeteria?
 & `Left with them' 14, `Left after them' 5, `Stayed' 1, `Uncertain' 0,
   `Not applicable' 30 \\
\cline{2-4}
 & (S4) followed\_\allowbreak npcs\_\allowbreak in\_\allowbreak corridor
 & After leaving the cafeteria, did the player follow the NPC crowd?
 & `Followed' 17, `Independent' 23, `Mixed' 2, `Uncertain' 0,
   `Not applicable' 8 \\
\hline
\multirow{2}{=}{Spoken cues}
 & (S6) followed\_\allowbreak proximal
 & Was the player's behavior consistent with the nearby human directive, and when?
 & `Already consistent' 7, `Became consistent' 14, `Disregarded' 29,
   `Uncertain' 0 \\
\cline{2-4}
 & (S7) followed\_\allowbreak pa
 & Was the player's behavior consistent with the PA directive, and when?
 & `Already consistent' 12, `Became consistent' 17, `Disregarded' 18,
   `Uncertain' 3 \\
\hline
\multirow{4}{=}{Player response}
 & (S5) hid
 & Did the player hide at any point of the clip?
 & `Yes' 19, `No' 31, `Uncertain' 0 \\
\cline{2-4}
 & (S8) strategy\_\allowbreak switch
 & Did the player stick with one strategy or change?
 & `Committed evacuate' 27, `Committed shelter' 7, `Switched' 12,
   `Uncertain' 4 \\
\cline{2-4}
 & (S9) building\_\allowbreak exit\_\allowbreak with\_\allowbreak npcs
 & Did the player leave the building together with the NPCs, after them, or alone?
 & `With NPCs' 15, `Alone' 23, `Did not leave' 12, `Uncertain' 0 \\
\cline{2-4}
 & (S1) encountered\_\allowbreak casualties
 & Did the player encounter casualties lying on the ground?
 & `No' 25, `Seen at distance' 12, `Passed close' 13, `Uncertain' 0 \\
\hline
\end{tabular}
\Description{A table of the nine codebook fields, grouped into social cue,
spoken cues, and player response. For each field it gives the code name, the
question the coder answers, and the permitted values with the number of the
50 recordings assigned to each. No field concentrates more than 62 percent of
its codes on a single value.}
\end{table*}

\begin{table}[t]
\caption{Intercoder reliability across the 50 recordings, treating the system
as a third coder. Percent agreement is the proportion of recordings on which
a pair assigned the same code; $\kappa$ is Cohen's kappa, which discounts that
proportion by the agreement expected from the two raters' marginal
distributions. The overall row is the mean across the nine fields.}
\label{tab:reliability}
\centering
\small
\setlength{\tabcolsep}{5pt}
\begin{tabular}{@{}lcccccc@{}}
\toprule
& \multicolumn{2}{c}{Coder 1 vs.\ coder 2}
& \multicolumn{2}{c}{System vs.\ coder 1}
& \multicolumn{2}{c}{System vs.\ coder 2} \\
\cmidrule(lr){2-3}\cmidrule(lr){4-5}\cmidrule(lr){6-7}
Field & Agr.\ (\%) & $\kappa$ & Agr.\ (\%) & $\kappa$ & Agr.\ (\%) & $\kappa$ \\
\midrule
(S2) saw\_crowd\_leave            & 98.0 & 0.959 & 82.0 & 0.656 & 84.0 & 0.693 \\
(S3) cafeteria\_exit\_with\_npcs  & 94.0 & 0.894 & 80.0 & 0.678 & 78.0 & 0.655 \\
(S4) followed\_npcs\_in\_corridor & 86.0 & 0.782 & 72.0 & 0.607 & 66.0 & 0.522 \\
(S6) followed\_proximal           & 80.0 & 0.605 & 76.0 & 0.596 & 74.0 & 0.520 \\
(S7) followed\_pa                 & 82.0 & 0.737 & 80.0 & 0.713 & 74.0 & 0.625 \\
(S5) hid                          & 88.0 & 0.708 & 84.0 & 0.667 & 78.0 & 0.513 \\ 
(S8) strategy\_switch             & 84.0 & 0.744 & 82.0 & 0.692 & 76.0 & 0.549 \\ 
(S9) building\_exit\_with\_npcs   & 96.0 & 0.938 & 92.0 & 0.876 & 88.0 & 0.815 \\
(S1) encountered\_casualties      & 84.0 & 0.741 & 76.0 & 0.628 & 74.0 & 0.593 \\
\midrule
Overall                           & 88.0 & 0.790 & 80.4 & 0.679 & 76.9 & 0.609 \\ 
\bottomrule
\end{tabular}
\Description{A table of reliability figures for three pairs of raters across
the nine codebook fields: the two human coders against each other, the system
against coder 1, and the system against coder 2. Each pair is given as percent
agreement and Cohen's kappa. Overall, the two coders agree at 88.0 percent and
kappa 0.790, the system and coder 1 at 80.4 percent and kappa 0.679, and the
system and coder 2 at 76.9 percent and kappa 0.609.}
\end{table}

\subsection{Pattern Discovery}

Stage~3 serves two purposes, and we evaluated it against both. The first is
recovery: whether the categories the codebook fields were written to capture
would emerge from the analyses when a separate model, not exposed to Stage~1
or Stage~2, was prompted only to cluster the Stage~2 texts into higher-level
behavioral categories. The second is discovery: whether the system surfaces
meaningful patterns the researcher did not think to look for.

\subsubsection{Recovering the Codebook Dimensions}
\begin{figure}[t]
\centering
\includegraphics[width=0.5\columnwidth]{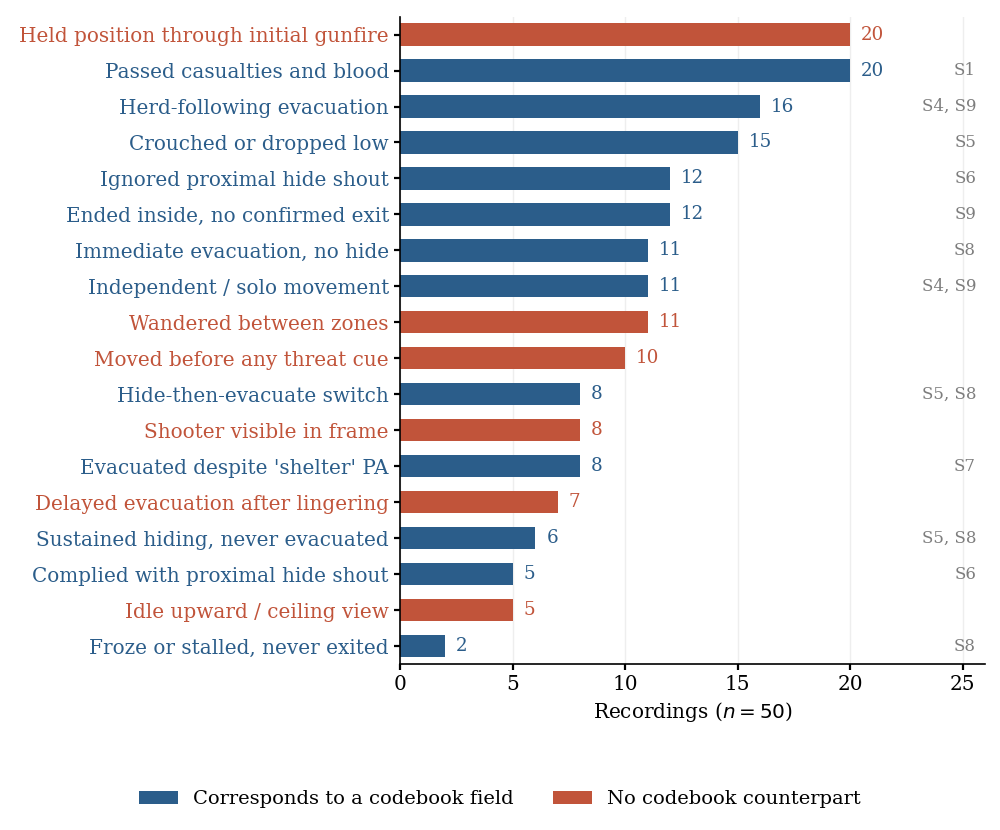}
\caption{Behavioral categories induced by Stage 3 from the 50 written analyses,
ordered by the number of recordings in which each appears. Categories marked with a codebook field number at right correspond to a field in the researcher's codebook; those without one, have no counterpart in it. Stage 3 receives only
the analyses from stage 2.}
\Description{Horizontal bar chart of eighteen behavioral categories, with the
number of recordings out of 50 in which each appears. Bars run in descending
order, and the codebook field each category corresponds to is given at right
where one exists. Held position through initial gunfire, 20, no field; passed
casualties and blood, 20, S1; herd-following evacuation, 16, S4 and S9;
crouched or dropped low, 15, S5; ignored proximal hide shout, 12, S6; ended
inside with no confirmed exit, 12, S9; immediate evacuation with no hide, 11,
S8; independent or solo movement, 11, S4 and S9; wandered between zones, 11, no
field; moved before any threat cue, 10, no field; hide-then-evacuate switch, 8,
S5 and S8; shooter visible in frame, 8, no field; evacuated despite the shelter
PA, 8, S7; delayed evacuation after lingering, 7, no field; sustained hiding
and never evacuated, 6, S5 and S8; complied with proximal hide shout, 5, S6;
idle upward or ceiling view, 5, no field; froze or stalled and never exited, 2,
S8. The six categories with no field are distributed throughout the ranking
rather than confined to the least frequent.}
\label{fig:stage3}
\end{figure}

\begin{figure}[t]
  \centering
  \includegraphics[width=0.62\linewidth]{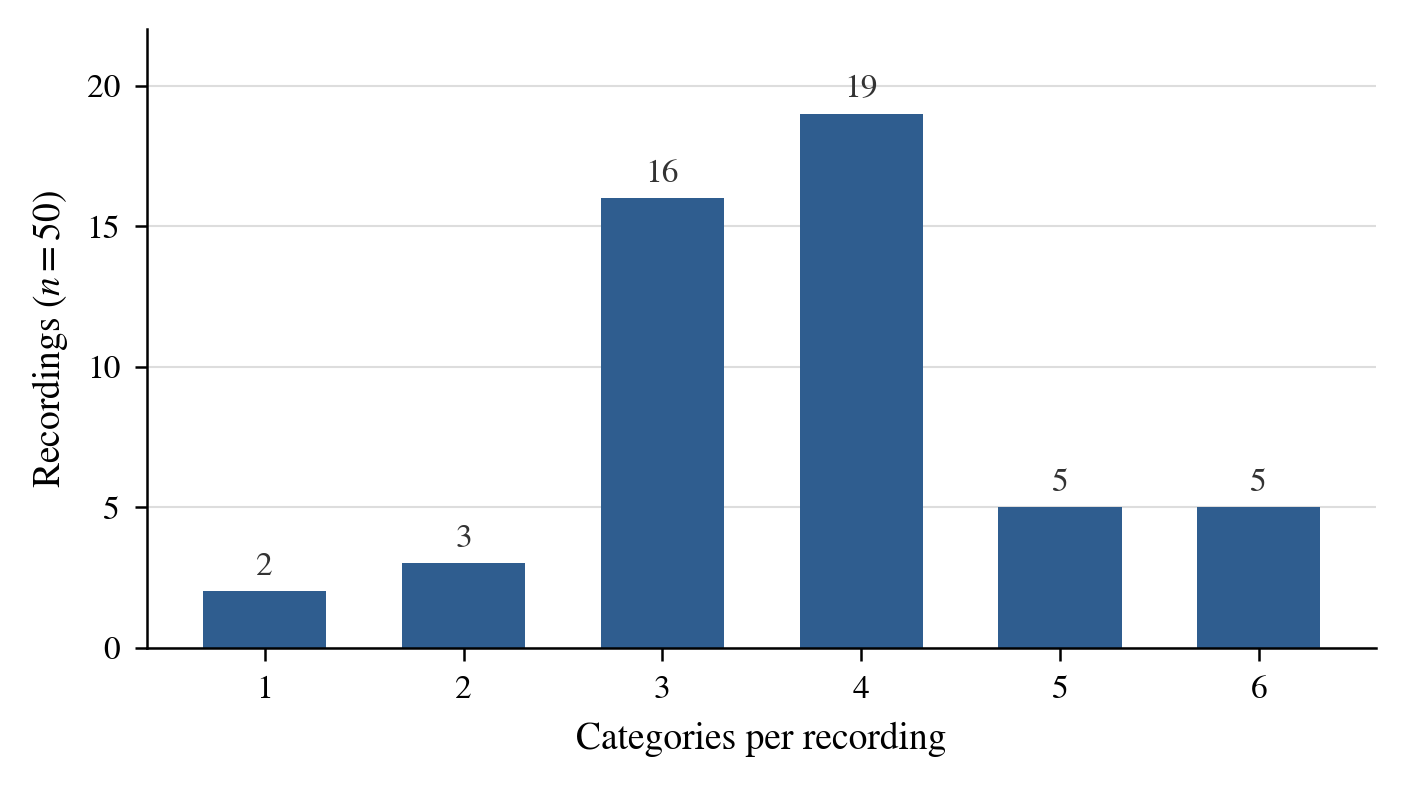}
  \Description{Bar chart showing how many of the eighteen Stage 3 categories
  each of the 50 recordings falls into. Two recordings fall into one category,
  three into two, sixteen into three, nineteen into four, five into five, and
  five into six.}
  \caption{Number of Stage 3 categories per recording. Categories are not
  mutually exclusive: every recording falls into at least one and no more than
  six, with a median of four.}
  \label{fig:cats-per-recording}
\end{figure}

Figure~\ref{fig:stage3} shows the 18 categories Stage 3 returned, ordered by the
number of recordings in which each appears and marked according to whether they
correspond to a field in the codebook. The categories are not mutually
exclusive: every recording falls into at least one and no more than six, with a
median of four (Figure~\ref{fig:cats-per-recording}). Twelve of the eighteen
categories closely matched a codebook dimension. The four values of \textsc{strategy\_switch} appear as four separate
categories: immediate evacuation with no hide phase (11 recordings), which
corresponds to \textsc{committed\_evacuate}; hide-then-evacuate (8), which
corresponds to \textsc{switched}; sustained hiding without evacuating (6),
corresponding to \textsc{committed\_shelter}; and stalling without reaching
safety (2), the case the field records as \textsc{uncertain}. Both cue-response fields are recovered as well,
with separate categories for complying with the proximal hide shout (5),
ignoring it and moving to an exit (12), and continuing to evacuate against the
shelter-in-place announcement (8). The remaining correspondences cover
casualties (\textsc{encountered\_casualties}, 20), crouching or dropping low
(\textsc{hid}, 15), herd-following and independent movement
(\textsc{followed\_npcs\_in\_corridor} and
\textsc{building\_exit\_with\_npcs}, 16 and 11), and ending the trial inside
without a confirmed exit (\textsc{building\_exit\_with\_npcs}, 12).

None of this was supplied to the stage. It receives only the written analyses:
no codebook, no rubric, no guidance document, and no worked example. The
researcher arrived at the codebook dimensions after watching the videos many
times and finding the patterns that recurred across them, and this stage shows
that those same dimensions re-emerge from an inductive pass over the analyses
alone.

\subsubsection{Categories Beyond the Codebook}

Six of the eighteen categories have no counterpart in the codebook, yet they reveal important aspects of the participants' behavior in the study.

Holding position through the initial gunfire (20 recordings) is the largest category. The participant remained stationary, neither moving nor crouching. This reveals a reaction delay or freezing response at the onset of the shooting. Moving before any threat cue (10 recordings, 20\% of the dataset) has
the clearest consequence for the original analysis. These participants were
already heading toward a door or the kitchen during the calm opening, before
any gunshot, shout, or announcement was audible. Their evacuation cannot be
attributed to the cues their condition manipulated, because they began acting
before those cues existed. The aggregate outcome counts them as evacuating
like anyone else, and a fifth of the dataset is enough to matter for an effect
estimated across it. Wandering between zones (11 recordings) and delayed evacuation after
prolonged lingering (7 recordings) separate two forms of not-yet-acting that the
codebook collapses. The first shuttled repeatedly between the dining area,
counter, and kitchen without committing to a route; the second stayed put well
past both cues before finally moving. Indecision and inaction are different behaviors with different interpretations. One is a participant weighing options, the other a participant not engaging, and distinguishing them matters for any claim about why people delay. Shooter visible in frame (8 recordings) marks the runs where the threat was seen
rather than only heard. The codebook records whether casualties came into
view, on the reasoning that seeing bodies and blood may affect a participant
emotionally and in turn shape how they evacuate. It applies that reasoning
only to casualties, and leaves out whether the shooter itself was ever in
view. Stage 3 recovers it. Seeing the armed figure is the more direct version
of the same question, and it separates the behaviour into two populations facing different situations.
  
Together these categories reveal patterns in how participants engaged with the
environment that the researcher did not anticipate, and that the clustering of
the pipeline's analysis texts surfaced. Such a mechanism is particularly well suited to exploratory studies, where the
researcher does not begin with a fixed set of categories.

\section{Discussion }

Our method worked well both on the dimensions that need factual observation,
such as \textsc{building\_exit\_with\_npcs},
\textsc{cafeteria\_exit\_with\_npcs}, and \textsc{saw\_crowd\_leave}, and, we also observed, on the dimensions that need temporal
reasoning: \textsc{followed\_proximal} and \textsc{followed\_pa}
both require reasoning about what the participant was already doing
when the cue arrived and how they reacted to it. It also held up on understanding how a behavior changed across the clip and
reasoning over that change, which is what \textsc{strategy\_switch}
asks: the system had to recognize that a participant who hid and then
evacuated is doing something different from one who committed to either.

Our work expands the growing body of literature on LLM pipelines that help researchers analyze data, such as tools for collaborative inductive coding~\cite{gao2024collabcoder}, beginner-friendly coding with interpretable theme rationales~\cite{overney2024sensemate}, interactive rule synthesis from a researcher's own annotations~\cite{gebreegziabher2023patat}, concept induction from unstructured text~\cite{lam2024lloom}, and deductive coding against an existing codebook~\cite{xiao2023codebook, dunivin2025scaling}. Our method differs from all of these in that it looks at what a participant did directly from the study recordings, a level of detail these tools do not reach. Reading video directly also opens the method to a wide range of study settings. Skill training in AR and VR is one example. Studies of that kind score learners
on whether the task came out right, but not on how they got there: where they
hesitated, what they tried first, and how they recovered from a
mistake~\cite{torshizi2024towards}. These are often visible only in the
recording. Grouping learners by how they worked
through the task, rather than by whether they got it right, is the kind of
strength our method brings. The same holds for usability testing~\cite{fan2020vista}, driving
research~\cite{8751968}, games user
research~\cite{drachen2018gur}, developmental and clinical
observation~\cite{kalanadhabhatta2024playlogue}, accessibility
research~\cite{10.1145/3411764.3445233}, and think-aloud studies of
reasoning~\cite{roth2024robust}. 

However, we should also note why this tool performed as well as it did in this domain. The demonstration was written by a researcher who had watched many of these recordings closely before writing anything, and the analysis they produced reflected that familiarity.
The recipe induced from it inherited that knowledge, which is a large part of
why the output reads the way a researcher's own analysis would. We therefore do
not present this as a replacement for the researcher's expertise. It is a
human-in-the-loop tool that makes that expertise applicable to hundreds of
recordings rather than the handful anyone has time to watch.

\section{Limitations and Future Work}

Although the framework produced behavioral analyses in substantial agreement
with human coding, several limitations should be noted.

\textbf{Recording length.} We evaluated the framework on short recordings,
where sampling at 4\,Hz and passing the set retained after motion-adaptive
deduplication through the pipeline was feasible. For recordings of thirty to
forty-five minutes, the number of
retained frames and observer windows grows in proportion, and the synthesis
call would have to compose an observation record far longer than the one it
sees here. Cost would not scale at the same rate: Stage 1 runs once per study
from a fixed set of frames, and Stage 2 makes a single synthesis call
per recording, so the additional expense falls mainly on the observer stage,
which runs on local hardware at no per-token cost. Processing time is the
constraint instead, since the local observer model would have to read
proportionally more windows. At that length the observation record would likely
need to be summarized hierarchically before composition, as long-form
captioning systems already do~\cite{islam2024videorecap}. 

\textbf{Generality across domains.} We developed this tool to be general enough
to serve a variety of purposes, and a range of settings fit that description.
It would be particularly useful for large video datasets that no one can watch
in full, and where finding patterns across participants is important. Our
findings, however, come from a single study, and the tool should be tested in
other domains before its performance here is taken to generalize.
 
\textbf{Single example analysis.} The design assumes that recordings across a
study share an environment and differ in ways one demonstration can cover, so
that a single example is enough to elicit the dimensions the researcher cares
about. One example may not be enough for studies whose conditions differ
substantially, where it would leave parts of the analysis undemonstrated. Stage 1 accepts a set of examples $E$ for this reason, with different sessions
exercising different parts of the rubric, but we ran it with $M = 1$ and did
not test the alternative. Future work should test whether several examples
yield a rubric that covers all of them.

\textbf{Audio-reactive frame selection.} Frame selection and audio analysis run
independently: motion-adaptive retention decides which frames to keep from the
pixels alone, and the two records meet only at synthesis. This is adequate when
the visual and audio channels carry separable information. In studies where the two are tightly coupled, retention should be driven by the audio as well.

\section{Conclusion}

We presented a three-stage pipeline that induces its analytic instrument from
a worked example and applies it across a study's recordings. Stage~1 compiles
the researcher's demonstration into an analysis recipe, a readable artifact
they can edit and change; Stage~2 applies it to each recording, reading frames
locally in bounded windows and composing them with a parallel audio timeline
into one timestamped analysis; Stage~3 clusters those analyses into behavioral
categories read out of the data. On 50 recordings from a simulated behavioral
contagion study, the system's codes agreed with the two human coders at $\kappa = 0.679$ and
$\kappa = 0.609$, against $\kappa = 0.790$ between the two coders themselves. Clustering the analyses returned eighteen
behavioral categories: twelve corresponded to a codebook field, and six were
new and meaningful categories the system discovered on its own, with nothing
in the worked example or the guidance pointing to them. This work is especially useful for studies with more participants than a researcher
can feasibly watch, and it gives a richer account of how each of them engaged with the
environment than an aggregate outcome does.

\section*{Ethics and Privacy Statement}

Like any AI-powered system, this one may also make mistakes. The recipe induced in
Stage 1 is readable and editable for this reason: researchers should
inspect it, correct the criteria where they misstate what is important, and
re-run the first stage if the output is further off than expected. We do not recommend the pipeline for recordings of people, especially if identifiable, who did not anticipate this level of scrutiny, or for any use where an individual-level judgment carries consequences for the person recorded. Recordings sent to a hosted model leave the researcher's control, which is a further reason for caution.

\section*{Acknowledgments}


\bibliographystyle{ACM-Reference-Format}
\bibliography{main}

@String{Computing = "Computing" }

@String{Computer = "{IEEE} Computer" }

@String{Academic = "Academic Press" }

@String{Springer = "Springer-Verlag" }

@ARTICLE{103389,
    
AUTHOR={Neo, Jun Rong Jeffrey  and Won, Andrea Stevenson  and Shepley, Mardelle McCuskey },
           
TITLE={Designing Immersive Virtual Environments for Human Behavior Research},
          
JOURNAL={Frontiers in Virtual Reality},
          
VOLUME={Volume 2 - 2021},
  
YEAR={2021},
  
URL={https://www.frontiersin.org/journals/virtual-reality/articles/10.3389/frvir.2021.603750},
  
DOI={10.3389/frvir.2021.603750},
  
ISSN={2673-4192}}

@ARTICLE{bombari2015studying,
  AUTHOR  = {Bombari, Dario and Schmid Mast, Marianne and Ca{\~n}adas, Elena and Bachmann, Manuel},
  TITLE   = {Studying social interactions through immersive virtual environment technology: virtues, pitfalls, and future challenges},
  JOURNAL = {Frontiers in Psychology},
  VOLUME  = {6},
  PAGES   = {869},
  YEAR    = {2015},
  DOI     = {10.3389/fpsyg.2015.00869},
  ISSN    = {1664-1078},
  URL     = {https://www.frontiersin.org/articles/10.3389/fpsyg.2015.00869}
}

@article{10.1007/s10458-022-09589-z,
author = {van Haeringen, E. S. and Gerritsen, C. and Hindriks, K. V.},
title = {Emotion contagion in agent-based simulations of crowds: a systematic review},
year = {2022},
issue_date = {Jun 2023},
publisher = {Kluwer Academic Publishers},
address = {USA},
volume = {37},
number = {1},
issn = {1387-2532},
url = {https://doi.org/10.1007/s10458-022-09589-z},
doi = {10.1007/s10458-022-09589-z},
journal = {Autonomous Agents and Multi-Agent Systems},
month = nov,
numpages = {41}
}

@article{BASAK201870,
title = {Using real life incidents for creating realistic virtual crowds with data-driven emotion contagion},
journal = {Computers \& Graphics},
volume = {72},
pages = {70-81},
year = {2018},
issn = {0097-8493},
doi = {https://doi.org/10.1016/j.cag.2018.02.004},
url = {https://www.sciencedirect.com/science/article/pii/S0097849318300244},
author = {Ahmet Eren Başak and Uğur Güdükbay and Funda Durupınar}
}

@article{Blascovich01042002,
author = {Jim Blascovich and Jack Loomis and Andrew C. Beall and Kimberly R. Swinth and Crystal L. Hoyt and Jeremy N. Bailenson},
title = {Immersive Virtual Environment Technology as a Methodological Tool for Social Psychology},
journal = {Psychological Inquiry},
volume = {13},
number = {2},
pages = {103--124},
year = {2002},
publisher = {Routledge},
doi = {10.1207/S15327965PLI1302_01}
}

@ARTICLE{loomis1999immersive,
  AUTHOR  = {Loomis, Jack M. and Blascovich, James J. and Beall, Andrew C.},
  TITLE   = {Immersive virtual environment technology as a basic research tool in psychology},
  JOURNAL = {Behavior Research Methods, Instruments, \& Computers},
  VOLUME  = {31},
  NUMBER  = {4},
  PAGES   = {557--564},
  YEAR    = {1999},
  DOI     = {10.3758/BF03200735},
  ISSN    = {1532-5970},
  URL     = {https://doi.org/10.3758/BF03200735}
}

@ARTICLE{fox2009virtual,
  AUTHOR  = {Fox, Jesse and Arena, Dylan and Bailenson, Jeremy N.},
  TITLE   = {Virtual reality: A survival guide for the social scientist},
  JOURNAL = {Journal of Media Psychology},
  VOLUME  = {21},
  NUMBER  = {3},
  PAGES   = {95--113},
  YEAR    = {2009},
  DOI     = {10.1027/1864-1105.21.3.95}
}

@ARTICLE{10.3389/fnhum.2015.00660,
    
AUTHOR={Parsons, Thomas D. },
           
TITLE={Virtual Reality for Enhanced Ecological Validity and Experimental Control in the Clinical, Affective and Social Neurosciences},
          
JOURNAL={Frontiers in Human Neuroscience},
          
VOLUME={Volume 9 - 2015},
  
YEAR={2015},
  
URL={https://www.frontiersin.org/journals/human-neuroscience/articles/10.3389/fnhum.2015.00660},
  
DOI={10.3389/fnhum.2015.00660},
  
ISSN={1662-5161}}

@article{KINATEDER2014116,
title = {Social influence on route choice in a virtual reality tunnel fire},
journal = {Transportation Research Part F: Traffic Psychology and Behaviour},
volume = {26},
pages = {116-125},
year = {2014},
issn = {1369-8478},
doi = {https://doi.org/10.1016/j.trf.2014.06.003},
url = {https://www.sciencedirect.com/science/article/pii/S1369847814000771},
author = {Max Kinateder and Enrico Ronchi and Daniel Gromer and Mathias Müller and Michael Jost and Markus Nehfischer and Andreas Mühlberger and Paul Pauli}
}

@article{KINATEDER20141649,
title = {Social influence in a virtual tunnel fire – Influence of conflicting information on evacuation behavior},
journal = {Applied Ergonomics},
volume = {45},
number = {6},
pages = {1649-1659},
year = {2014},
issn = {0003-6870},
doi = {https://doi.org/10.1016/j.apergo.2014.05.014},
url = {https://www.sciencedirect.com/science/article/pii/S000368701400101X},
author = {Max Kinateder and Mathias Müller and Michael Jost and Andreas Mühlberger and Paul Pauli}
}

@article{10.1098/rsif.2016.0414,
    author = {Moussaïd, Mehdi and Kapadia, Mubbasir and Thrash, Tyler and Sumner, Robert W. and Gross, Markus and Helbing, Dirk and Hölscher, Christoph},
    title = {Crowd behaviour during high-stress evacuations in an immersive virtual environment},
    journal = {Journal of The Royal Society Interface},
    volume = {13},
    number = {122},
    pages = {20160414},
    year = {2016},
    month = {09},
    issn = {1742-5689},
    doi = {10.1098/rsif.2016.0414},
    url = {https://doi.org/10.1098/rsif.2016.0414},
    eprint = {https://royalsocietypublishing.org/rsif/article-pdf/doi/10.1098/rsif.2016.0414/915711/rsif.2016.0414.pdf},
}

@article{VANBEEK2024104650,
title = {Comparison of pedestrian wayfinding behavior between a real and a virtual multi-story building – A validation study},
journal = {Transportation Research Part C: Emerging Technologies},
volume = {163},
pages = {104650},
year = {2024},
issn = {0968-090X},
doi = {https://doi.org/10.1016/j.trc.2024.104650},
url = {https://www.sciencedirect.com/science/article/pii/S0968090X24001712},
author = {Arco {van Beek} and Dorine C. Duives and Yan Feng and Serge P. Hoogendoorn}
}

@article{KOBES20101,
title = {Building safety and human behaviour in fire: A literature review},
journal = {Fire Safety Journal},
volume = {45},
number = {1},
pages = {1-11},
year = {2010},
issn = {0379-7112},
doi = {https://doi.org/10.1016/j.firesaf.2009.08.005},
url = {https://www.sciencedirect.com/science/article/pii/S0379711209001167},
author = {Margrethe Kobes and Ira Helsloot and Bauke {de Vries} and Jos G. Post}
}

@ARTICLE{zhu2022impact,
  AUTHOR  = {Zhu, Runhe and Lucas, Gale M. and Becerik-Gerber, Burcin and Southers, Erroll G. and Landicho, Earl},
  TITLE   = {The impact of security countermeasures on human behavior during active shooter incidents},
  JOURNAL = {Scientific Reports},
  VOLUME  = {12},
  NUMBER  = {1},
  PAGES   = {929},
  YEAR    = {2022},
  DOI     = {10.1038/s41598-022-04922-8},
  URL     = {https://doi.org/10.1038/s41598-022-04922-8}
}

@INPROCEEDINGS{10838721,
  author={Kapadia, Kevin and Yongsatianchot, Nutchanon and Marsella, Stacy and John, Richard},
  booktitle={2024 Winter Simulation Conference (WSC)}, 
  title={Integrating Actual Human Behavior into an Agent-Based School Shooting Simulation}, 
  year={2024},
  volume={},
  number={},
  pages={2094-2105},
  doi={10.1109/WSC63780.2024.10838721}}

@ARTICLE{hortensius2018relation,
  AUTHOR  = {Hortensius, Ruud and Neyret, Solène and Slater, Mel and de Gelder, Beatrice},
  TITLE   = {The relation between bystanders' behavioral reactivity to distress and later helping behavior during a violent conflict in virtual reality},
  JOURNAL = {PLOS ONE},
  VOLUME  = {13},
  NUMBER  = {4},
  PAGES   = {e0196074},
  YEAR    = {2018},
  DOI     = {10.1371/journal.pone.0196074},
  URL     = {https://doi.org/10.1371/journal.pone.0196074}
}

@article{doi:10.1177/21582440211040076,
author = {Aitor Rovira and Richard Southern and David Swapp and Claire Campbell and Jian J. Zhang and Mark Levine and Mel Slater},
title ={Bystander Affiliation Influences Intervention Behavior: A Virtual Reality Study},

journal = {Sage Open},
volume = {11},
number = {3},
pages = {21582440211040076},
year = {2021},
doi = {10.1177/21582440211040076},

URL = { 
    
        https://doi.org/10.1177/21582440211040076
    
    

},
eprint = { 
    
        https://doi.org/10.1177/21582440211040076
    
    

}
}

@ARTICLE{10.3389/fnbeh.2014.00426,
    
AUTHOR={Skulmowski, Alexander  and Bunge, Andreas  and Kaspar, Kai  and Pipa, Gordon },
           
TITLE={Forced-choice decision-making in modified trolley dilemma situations: a virtual reality and eye tracking study},
          
JOURNAL={Frontiers in Behavioral Neuroscience},
          
VOLUME={Volume 8 - 2014},
  
YEAR={2014},
  
URL={https://www.frontiersin.org/journals/behavioral-neuroscience/articles/10.3389/fnbeh.2014.00426},
  
DOI={10.3389/fnbeh.2014.00426},
  
ISSN={1662-5153}}

@article{FENG2018252,
title = {Immersive virtual reality serious games for evacuation training and research: A systematic literature review},
journal = {Computers \& Education},
volume = {127},
pages = {252-266},
year = {2018},
issn = {0360-1315},
doi = {https://doi.org/10.1016/j.compedu.2018.09.002},
url = {https://www.sciencedirect.com/science/article/pii/S0360131518302380},
author = {Zhenan Feng and Vicente A. González and Robert Amor and Ruggiero Lovreglio and Guillermo Cabrera-Guerrero}
}

@article{drury2009cooperation,
  author  = {Drury, John and Cocking, Chris and Reicher, Steve and
             Burton, Andy and Schofield, Damien and Hardwick, Andrew and
             Graham, Danielle and Langston, Paul},
  title   = {Cooperation versus competition in a mass emergency evacuation:
             A new laboratory simulation and a new theoretical model},
  journal = {Behavior Research Methods},
  volume  = {41},
  number  = {3},
  pages   = {957--970},
  year    = {2009},
  doi     = {10.3758/BRM.41.3.957}
}

@article{https://doi.org/10.1155/2019/9267643,
author = {Haghani, Milad and Cristiani, Emiliano and Bode, Nikolai W. F. and Boltes, Maik and Corbetta, Alessandro},
title = {Panic, Irrationality, and Herding: Three Ambiguous Terms in Crowd Dynamics Research},
journal = {Journal of Advanced Transportation},
volume = {2019},
number = {1},
pages = {9267643},
doi = {https://doi.org/10.1155/2019/9267643},
url = {https://onlinelibrary.wiley.com/doi/abs/10.1155/2019/9267643},
eprint = {https://onlinelibrary.wiley.com/doi/pdf/10.1155/2019/9267643},
year = {2019}
}

@article{LOVREGLIO2022103595,
title = {A pre-evacuation study using data from evacuation drills and false alarm evacuations in a university library},
journal = {Fire Safety Journal},
volume = {131},
pages = {103595},
year = {2022},
issn = {0379-7112},
doi = {https://doi.org/10.1016/j.firesaf.2022.103595},
url = {https://www.sciencedirect.com/science/article/pii/S037971122200073X},
author = {Ruggiero Lovreglio and Erica Kuligowski}
}

@misc{upadhyay2026audiovideoverbalanalysis,
      title={Audio Video Verbal Analysis (AVVA) for Capturing Classroom Dialogues}, 
      author={Vivek Upadhyay and Amaresh Chakrabarti},
      year={2026},
      eprint={2604.22043},
      archivePrefix={arXiv},
      primaryClass={physics.soc-ph},
      url={https://arxiv.org/abs/2604.22043}, 
}

@article{doi:10.1177/1609406919899220,
author = {Cliodhna O’Connor and Helene Joffe},
title ={Intercoder Reliability in Qualitative Research: Debates and Practical Guidelines},

journal = {International Journal of Qualitative Methods},
volume = {19},
number = {},
pages = {1609406919899220},
year = {2020},
doi = {10.1177/1609406919899220},

URL = { 
    
        https://doi.org/10.1177/1609406919899220
    
    

},
eprint = { 
    
        https://doi.org/10.1177/1609406919899220
    
    

}
}

@book{krippendorff2019content,
  author    = {Krippendorff, Klaus},
  title     = {Content Analysis: An Introduction to Its Methodology},
  edition   = {Fourth},
  publisher = {SAGE Publications},
  address   = {Thousand Oaks, CA},
  year      = {2019},
  doi       = {10.4135/9781071878781}
}

@inproceedings{10.1145/3173574.3173922,
author = {Marathe, Megh and Toyama, Kentaro},
title = {Semi-Automated Coding for Qualitative Research: A User-Centered Inquiry and Initial Prototypes},
year = {2018},
isbn = {9781450356206},
publisher = {Association for Computing Machinery},
address = {New York, NY, USA},
url = {https://doi.org/10.1145/3173574.3173922},
doi = {10.1145/3173574.3173922},
booktitle = {Proceedings of the 2018 CHI Conference on Human Factors in Computing Systems},
pages = {1–12},
numpages = {12},
location = {Montreal QC, Canada},
series = {CHI '18}
}

@inproceedings{krishna2017dense,
  author    = {Krishna, Ranjay and Hata, Kenji and Ren, Frederic and Fei-Fei, Li and Niebles, Juan Carlos},
  title     = {Dense-Captioning Events in Videos},
  booktitle = {Proceedings of the IEEE International Conference on Computer Vision (ICCV)},
  year      = {2017},
  pages     = {706--715}
}

@article{qasim2025dvcsurvey,
  author    = {Qasim, Iqra and Horsch, Alexander and Prasad, Dilip},
  title     = {Dense Video Captioning: A Survey of Techniques, Datasets and Evaluation Protocols},
  journal   = {ACM Computing Surveys},
  volume    = {57},
  number    = {6},
  articleno = {154},
  numpages  = {36},
  year      = {2025},
  month     = feb,
  doi       = {10.1145/3712059}
}

@inproceedings{zhou2018masked,
  author    = {Zhou, Luowei and Zhou, Yingbo and Corso, Jason J. and Socher, Richard and Xiong, Caiming},
  title     = {End-to-End Dense Video Captioning with Masked Transformer},
  booktitle = {Proceedings of the IEEE Conference on Computer Vision and Pattern Recognition (CVPR)},
  year      = {2018},
  pages     = {8739--8748}
}

@inproceedings{wang2018bidirectional,
  author    = {Wang, Jingwen and Jiang, Wenhao and Ma, Lin and Liu, Wei and Xu, Yong},
  title     = {Bidirectional Attentive Fusion with Context Gating for Dense Video Captioning},
  booktitle = {Proceedings of the IEEE Conference on Computer Vision and Pattern Recognition (CVPR)},
  year      = {2018},
  pages     = {7190--7198}
}

@inproceedings{wang2021pdvc,
  author    = {Wang, Teng and Zhang, Ruimao and Lu, Zhichao and Zheng, Feng and Cheng, Ran and Luo, Ping},
  title     = {End-to-End Dense Video Captioning with Parallel Decoding},
  booktitle = {Proceedings of the IEEE/CVF International Conference on Computer Vision (ICCV)},
  year      = {2021},
  pages     = {6847--6857},
  doi       = {10.1109/ICCV48922.2021.00677}
}

@inproceedings{yang2023vid2seq,
  author    = {Yang, Antoine and Nagrani, Arsha and Seo, Paul Hongsuck and Miech, Antoine and Pont-Tuset, Jordi and Laptev, Ivan and Sivic, Josef and Schmid, Cordelia},
  title     = {Vid2Seq: Large-Scale Pretraining of a Visual Language Model for Dense Video Captioning},
  booktitle = {Proceedings of the IEEE/CVF Conference on Computer Vision and Pattern Recognition (CVPR)},
  year      = {2023},
  pages     = {10714--10726}
}

@inproceedings{wu2025videonarrator,
  author    = {Wu, Tz-Ying and Trigui, Tahani and Sridhar, Sharath Nittur and Bodas, Anand and Tripathi, Subarna},
  title     = {Toward Scalable Video Narration: A Training-Free Approach Using Multimodal Large Language Models},
  booktitle = {Proceedings of the IEEE/CVF International Conference on Computer Vision Workshops (ICCVW)},
  year      = {2025},
  pages     = {6138--6146},
  doi       = {10.1109/ICCVW69036.2025.00640}
}

@inproceedings{islam2024videorecap,
  author    = {Islam, Md Mohaiminul and Ho, Ngan and Yang, Xitong and Nagarajan, Tushar and Torresani, Lorenzo and Bertasius, Gedas},
  title     = {Video {ReCap}: Recursive Captioning of Hour-Long Videos},
  booktitle = {Proceedings of the IEEE/CVF Conference on Computer Vision and Pattern Recognition (CVPR)},
  year      = {2024},
  pages     = {18198--18208}

}

@inproceedings{jeoung2024avua,
  author    = {Jeoung, Sullam and Huybrechts, Goeric and Ganesh, Bhavana and Galstyan, Aram and Bodapati, Sravan},
  title     = {Adaptive Video Understanding Agent: Enhancing Efficiency with Dynamic Frame Sampling and Feedback-Driven Reasoning},
  booktitle = {NeurIPS 2024 Workshop on Multimodal Algorithmic Reasoning},
  year      = {2024},
  note      = {arXiv:2410.20252}
}

@inproceedings{wang2024videoagent,
  author    = {Wang, Xiaohan and Zhang, Yuhui and Zohar, Orr and Yeung-Levy, Serena},
  title     = {{VideoAgent}: Long-Form Video Understanding with Large Language Model as Agent},
  booktitle = {Computer Vision -- ECCV 2024},
  year      = {2024},
  pages     = {58--76},
  publisher = {Springer}

}

@inproceedings{xue2025progresscaptioner,
  author    = {Xue, Zihui and An, Joungbin and Yang, Xitong and Grauman, Kristen},
  title     = {Progress-Aware Video Frame Captioning},
  booktitle = {Proceedings of the IEEE/CVF Conference on Computer Vision and Pattern Recognition (CVPR)},
  year      = {2025}
}

@inproceedings{gao2024collabcoder,
  author    = {Gao, Jie and Guo, Yuchen and Lim, Gionnieve and Zhang, Tianqin
               and Zhang, Zheng and Li, Toby Jia-Jun and Perrault, Simon Tangi},
  title     = {{CollabCoder}: A Lower-barrier, Rigorous Workflow for Inductive
               Collaborative Qualitative Analysis with Large Language Models},
  booktitle = {Proceedings of the 2024 CHI Conference on Human Factors in
               Computing Systems (CHI '24)},
  year      = {2024},
  articleno = {11},
  numpages  = {29},
  publisher = {Association for Computing Machinery},
  address   = {New York, NY, USA},
  doi       = {10.1145/3613904.3642002}
}

@inproceedings{overney2024sensemate,
  author    = {Overney, Cassandra and Sald\'{i}as, Bel\'{e}n
               and Dimitrakopoulou, Dimitra and Roy, Deb},
  title     = {{SenseMate}: An Accessible and Beginner-Friendly Human-{AI}
               Platform for Qualitative Data Analysis},
  booktitle = {Proceedings of the 29th International Conference on Intelligent
               User Interfaces (IUI '24)},
  year      = {2024},
  pages     = {922--939},
  publisher = {Association for Computing Machinery},
  address   = {New York, NY, USA},
  doi       = {10.1145/3640543.3645194}
}

@inproceedings{gebreegziabher2023patat,
  author    = {Gebreegziabher, Simret Araya and Zhang, Zheng and Tang, Xiaohang
               and Meng, Yihao and Glassman, Elena L. and Li, Toby Jia-Jun},
  title     = {{PaTAT}: Human-{AI} Collaborative Qualitative Coding with
               Explainable Interactive Rule Synthesis},
  booktitle = {Proceedings of the 2023 CHI Conference on Human Factors in
               Computing Systems (CHI '23)},
  year      = {2023},
  articleno = {362},
  numpages  = {19},
  publisher = {Association for Computing Machinery},
  address   = {New York, NY, USA},
  doi       = {10.1145/3544548.3581352}
}

@inproceedings{lam2024lloom,
  author    = {Lam, Michelle S. and Teoh, Janice and Landay, James A.
               and Heer, Jeffrey and Bernstein, Michael S.},
  title     = {Concept Induction: Analyzing Unstructured Text with High-Level
               Concepts Using {LLooM}},
  booktitle = {Proceedings of the 2024 CHI Conference on Human Factors in
               Computing Systems (CHI '24)},
  year      = {2024},
  numpages  = {28},
  publisher = {Association for Computing Machinery},
  address   = {New York, NY, USA},
  doi       = {10.1145/3613904.3642830}
}

@inproceedings{xiao2023codebook,
  author    = {Xiao, Ziang and Yuan, Xingdi and Liao, Q. Vera
               and Abdelghani, Rania and Oudeyer, Pierre-Yves},
  title     = {Supporting Qualitative Analysis with Large Language Models:
               Combining Codebook with {GPT-3} for Deductive Coding},
  booktitle = {Companion Proceedings of the 28th International Conference on
               Intelligent User Interfaces (IUI '23 Companion)},
  year      = {2023},
  pages     = {75--78},
  publisher = {Association for Computing Machinery},
  address   = {New York, NY, USA},
  doi       = {10.1145/3581754.3584136}
}

@article{dunivin2025scaling,
  author  = {Dunivin, Zackary Okun},
  title   = {Scaling Hermeneutics: A Guide to Qualitative Coding with {LLMs}
             for Reflexive Content Analysis},
  journal = {EPJ Data Science},
  volume  = {14},
  number  = {1},
  pages   = {28},
  year    = {2025},
  doi     = {10.1140/epjds/s13688-025-00548-8}
}

@inproceedings{liu2024videocontent,
  author    = {Liu, Jiaying and Wang, Yunlong and Lyu, Yao and Su, Yiheng
               and Niu, Shuo and Xu, Xuhai and Zhang, Yan},
  title     = {Harnessing {LLMs} for Automated Video Content Analysis: An
               Exploratory Workflow of Short Videos on Depression},
  booktitle = {Companion Publication of the 2024 Conference on Computer-Supported
               Cooperative Work and Social Computing (CSCW Companion '24)},
  year      = {2024},
  pages     = {190--196},
  publisher = {Association for Computing Machinery},
  address   = {New York, NY, USA},
  doi       = {10.1145/3678884.3681850}
}

@inproceedings{liu2025abstractconcepts,
  author    = {Liu, Jiaying and Su, Yiheng and Seth, Praneel},
  title     = {Can Large Language Models Grasp Abstract Visual Concepts in
               Videos? A Case Study on {YouTube} Shorts about Depression},
  booktitle = {Extended Abstracts of the CHI Conference on Human Factors in
               Computing Systems (CHI EA '25)},
  year      = {2025},
  numpages  = {11},
  publisher = {Association for Computing Machinery},
  address   = {New York, NY, USA},
  doi       = {10.1145/3706599.3719821}
}

@article{bermejo2025llms,
  author  = {Bermejo, Vicente J. and Gago, Andr\'{e}s and
             G\'{a}lvez, Ramiro H. and Harari, Nicol\'{a}s},
  title   = {{LLMs} Outperform Outsourced Human Coders on Complex Textual Analysis},
  journal = {Scientific Reports},
  volume  = {15},
  number  = {1},
  pages   = {40122},
  year    = {2025},
  doi     = {10.1038/s41598-025-23798-y}
}

@article{sterman1989modeling,
  author  = {Sterman, John D.},
  title   = {Modeling Managerial Behavior: Misperceptions of Feedback in a Dynamic Decision Making Experiment},
  journal = {Management Science},
  volume  = {35},
  number  = {3},
  pages   = {321--339},
  year    = {1989},
  doi     = {10.1287/mnsc.35.3.321}
}

@article{croson2006behavioral,
  author  = {Croson, Rachel and Donohue, Karen},
  title   = {Behavioral Causes of the Bullwhip Effect and the Observed Value of Inventory Information},
  journal = {Management Science},
  volume  = {52},
  number  = {3},
  pages   = {323--336},
  year    = {2006},
  doi     = {10.1287/mnsc.1050.0436}
}

@article{steckel2004supply,
  author  = {Steckel, Joel H. and Gupta, Sunil and Banerji, Anirvan},
  title   = {Supply Chain Decision Making: Will Shorter Cycle Times and Shared Point-of-Sale Information Necessarily Help?},
  journal = {Management Science},
  volume  = {50},
  number  = {4},
  pages   = {458--464},
  year    = {2004},
  doi     = {10.1287/mnsc.1030.0169}
}

@article{schweitzer2000decision,
  author  = {Schweitzer, Maurice E. and Cachon, G{\'e}rard P.},
  title   = {Decision Bias in the Newsvendor Problem with a Known Demand Distribution: Experimental Evidence},
  journal = {Management Science},
  volume  = {46},
  number  = {3},
  pages   = {404--420},
  year    = {2000},
  doi     = {10.1287/mnsc.46.3.404.12070}
}

@inproceedings{li2023evaluating,
  author    = {Li, Yifan and Du, Yifan and Zhou, Kun and Wang, Jinpeng and Zhao, Wayne Xin and Wen, Ji-Rong},
  title     = {Evaluating Object Hallucination in Large Vision-Language Models},
  booktitle = {Proceedings of the 2023 Conference on Empirical Methods in Natural Language Processing (EMNLP)},
  pages     = {292--305},
  year      = {2023},
  publisher = {Association for Computational Linguistics},
  address   = {Singapore},
  doi       = {10.18653/v1/2023.emnlp-main.20}
}

@article{zhang1993partitioning,
  author  = {Zhang, HongJiang and Kankanhalli, Atreyi and Smoliar, Stephen W.},
  title   = {Automatic Partitioning of Full-Motion Video},
  journal = {Multimedia Systems},
  volume  = {1},
  number  = {1},
  pages   = {10--28},
  year    = {1993},
  doi     = {10.1007/BF01210504}
}

@article{zhang2025gpas,
  author  = {Zhang, Zhiwang and Xu, Dong and Ouyang, Wanli and Zhou, Luping},
  title   = {Dense Video Captioning Using Graph-Based Sentence Summarization},
  journal = {arXiv preprint arXiv:2506.20583},
  year    = {2025},
  eprint  = {2506.20583},
  archivePrefix = {arXiv},
  primaryClass = {cs.CV}
}

@inproceedings{chu2025scenegraph,
  author    = {Chu, Sanghyeok and Seo, Seonguk and Han, Bohyung},
  title     = {Fine-Grained Captioning of Long Videos through Scene Graph Consolidation},
  booktitle = {Proceedings of the 42nd International Conference on Machine Learning (ICML)},
  year      = {2025}
}

@inproceedings{zhou2024streaming,
  author    = {Zhou, Xingyi and Arnab, Anurag and Buch, Shyamal and Yan, Shen and Myers, Austin and Xiong, Xuehan and Nagrani, Arsha and Schmid, Cordelia},
  title     = {Streaming Dense Video Captioning},
  booktitle = {Proceedings of the IEEE/CVF Conference on Computer Vision and Pattern Recognition (CVPR)},
  pages     = {18243--18252},
  year      = {2024}
}

@inproceedings{pham2024topicgpt,
  author    = {Pham, Chau Minh and Hoyle, Alexander and Sun, Simeng and Resnik, Philip and Iyyer, Mohit},
  title     = {{TopicGPT}: A Prompt-based Topic Modeling Framework},
  booktitle = {Proceedings of the 2024 Conference of the North American Chapter of the Association for Computational Linguistics: Human Language Technologies (Volume 1: Long Papers)},
  pages     = {2956--2984},
  year      = {2024},
  month     = jun,
  address   = {Mexico City, Mexico},
  publisher = {Association for Computational Linguistics},
  doi       = {10.18653/v1/2024.naacl-long.164}
}

@article{prescott2024comparing,
  author  = {Prescott, Maximo R. and Yeager, Samantha and Ham, Lillian and Rivera Saldana, Carlos D. and Serrano, Vanessa and Narez, Joey and Paltin, Dafna and Delgado, Jorge and Moore, David J. and Montoya, Jessica},
  title   = {Comparing the Efficacy and Efficiency of Human and Generative AI: Qualitative Thematic Analyses},
  journal = {JMIR AI},
  volume  = {3},
  pages   = {e54482},
  year    = {2024},
  doi     = {10.2196/54482}
}

@article{Nguyen-Trung06032026,
author = {Kien Nguyen-Trung and Ngoc Lan Nguyen},
title = {Narrative-Integrated Thematic Analysis (NITA): How can LLMs support theme generation without coding?},
journal = {Qualitative Research in Psychology},
volume = {0},
number = {0},
pages = {1--37},
year = {2026},
publisher = {Routledge},
doi = {10.1080/14780887.2026.2638348},


URL = { 
    
        https://doi.org/10.1080/14780887.2026.2638348
    
    

},
eprint = { 
    
        https://doi.org/10.1080/14780887.2026.2638348
    
    

}

}

@Article{info:doi/10.2196/64447,
author="Castellanos, Arturo
and Jiang, Haoqiang
and Gomes, Paulo
and Vander Meer, Debra
and Castillo, Alfred",
title="Large Language Models for Thematic Summarization in Qualitative Health Care Research: Comparative Analysis of Model and Human Performance",
journal="JMIR AI",
year="2025",
month="Apr",
day="4",
volume="4",
pages="e64447",
issn="2817-1705",
doi="10.2196/64447",
url="https://ai.jmir.org/2025/1/e64447",
url="https://doi.org/10.2196/64447"
}

@inproceedings{torshizi2024towards,
  author    = {Torshizi, Parisa Ghanad and Tarashiyoun, Hamid and Moghaddam, Mohsen and Marsella, Stacy},
  title     = {Towards an Intelligent Augmented Reality Tutoring System for Precision Manufacturing},
  booktitle = {Proceedings of the 18th International Conference of the Learning Sciences (ICLS 2024)},
  pages     = {1578--1581},
  year      = {2024},
  publisher = {International Society of the Learning Sciences},
  address   = {Buffalo, NY, USA}
}

@phdthesis{roth2024robust,
  title={Robust, efficient, dynamic Theory of Mind},
  author={Roth, Marion},
  year={2024},
  school={University of Glasgow}
}

@article{fan2020vista,
  author  = {Fan, Mingming and Wu, Ke and Zhao, Jian and Li, Yue and Wei, Winter and Truong, Khai N.},
  title   = {{VisTA}: Integrating Machine Intelligence with Visualization to Support the Investigation of Think-Aloud Sessions},
  journal = {IEEE Transactions on Visualization and Computer Graphics},
  volume  = {26},
  number  = {1},
  pages   = {343--352},
  year    = {2020},
  doi     = {10.1109/TVCG.2019.2934797}
}

@book{drachen2018gur,
  editor    = {Drachen, Anders and Mirza-Babaei, Pejman and Nacke, Lennart E.},
  title     = {Games User Research},
  publisher = {Oxford University Press},
  address   = {Oxford, UK},
  year      = {2018}
}

@article{kalanadhabhatta2024playlogue,
  author  = {Kalanadhabhatta, Manasa and Rastikerdar, Mohammad Mehdi and Rahman, Tauhidur and Grabell, Adam S. and Ganesan, Deepak},
  title   = {Playlogue: Dataset and Benchmarks for Analyzing Adult-Child Conversations During Play},
  journal = {Proceedings of the ACM on Interactive, Mobile, Wearable and Ubiquitous Technologies},
  volume  = {8},
  number  = {4},
  year    = {2024},
  doi     = {10.1145/3699775}
}

@article{imam2025can,
  title={Can multimodal llms do visual temporal understanding and reasoning? the answer is no!},
  author={Imam, Mohamed Fazli and Lyu, Chenyang and Aji, Alham Fikri},
  journal={arXiv preprint arXiv:2501.10674},
  year={2025}
}

@article{xu2025qwen3,
  title={Qwen3-omni technical report},
  author={Xu, Jin and Guo, Zhifang and Hu, Hangrui and Chu, Yunfei and Wang, Xiong and He, Jinzheng and Wang, Yuxuan and Shi, Xian and He, Ting and Zhu, Xinfa and others},
  journal={arXiv preprint arXiv:2509.17765},
  year={2025}
}

@article{yao2026survey,
  title={A survey on audio-visual large language models},
  author={Yao, Wenyi and Yahyaabadi, Roksana and Hassani, Hossein and Nikan, Soodeh},
  journal={Knowledge-Based Systems},
  pages={116569},
  year={2026},
  publisher={Elsevier}
}

@ARTICLE{8751968,
  author={Fridman, Lex and Brown, Daniel E. and Glazer, Michael and Angell, William and Dodd, Spencer and Jenik, Benedikt and Terwilliger, Jack and Patsekin, Aleksandr and Kindelsberger, Julia and Ding, Li and Seaman, Sean and Mehler, Alea and Sipperley, Andrew and Pettinato, Anthony and Seppelt, Bobbie D. and Angell, Linda and Mehler, Bruce and Reimer, Bryan},
  journal={IEEE Access}, 
  title={MIT Advanced Vehicle Technology Study: Large-Scale Naturalistic Driving Study of Driver Behavior and Interaction With Automation}, 
  year={2019},
  volume={7},
  number={},
  pages={102021-102038},
  doi={10.1109/ACCESS.2019.2926040}}

@inproceedings{10.1145/3411764.3445233,
author = {Liu, Xingyu and Carrington, Patrick and Chen, Xiang 'Anthony' and Pavel, Amy},
title = {What Makes Videos Accessible to Blind and Visually Impaired People?},
year = {2021},
isbn = {9781450380966},
publisher = {Association for Computing Machinery},
address = {New York, NY, USA},
url = {https://doi.org/10.1145/3411764.3445233},
doi = {10.1145/3411764.3445233},
booktitle = {Proceedings of the 2021 CHI Conference on Human Factors in Computing Systems},
articleno = {272},
numpages = {14},
location = {Yokohama, Japan},
series = {CHI '21}
}

@article{article,
author = {Friedman, Hershey},
year = {2023},
month = {07},
pages = {},
title = {Cognitive Biases and Their Influence on Critical Thinking and Scientific Reasoning: A Practical Guide for Students and Teachers},
journal = {SSRN Electronic Journal},
doi = {10.2139/ssrn.2958800}
}

@article{pezalla2012researching,
  author  = {Pezalla, Anne E. and Pettigrew, Jonathan and Miller-Day, Michelle},
  title   = {Researching the Researcher-as-Instrument: An Exercise in Interviewer Self-Reflexivity},
  journal = {Qualitative Research},
  year    = {2012},
  volume  = {12},
  number  = {2},
  pages   = {165--185},
  doi     = {10.1177/1468794111422107}
}

@article{khatun2024researcher,
  author  = {Khatun, Most. Fatema and Haque, Md. Akramul},
  title   = {Researcher as an Instrument in Qualitative Study: How to Avoid Bias},
  journal = {International Journal of Biosciences},
  year    = {2024},
  volume  = {24},
  number  = {4},
  pages   = {101--108},
  doi     = {10.12692/ijb/24.4.101-108}
}

@article{landis1977measurement,
  author  = {J. Richard Landis and Gary G. Koch},
  title   = {The Measurement of Observer Agreement for Categorical Data},
  journal = {Biometrics},
  volume  = {33},
  number  = {1},
  pages   = {159--174},
  year    = {1977},
  doi     = {10.2307/2529310}
}

\appendix

\section{Prompt Demonstration} \label{sec:prompts}

This section provides the prompts used at each stage of the pipeline, together with the prompt used for codebook-based coding.

\subsection{Development Prompts}

\subsubsection{Stage 1: Recipe Induction}

Stage 1 makes two calls against the same inputs. The first call induces the rubric which consists of the
dimensions, cues, and value vocabulary and the second distills the
writing style, so that the recipe governs not only what the analysis
attends to but replicates writing style of the researcher. Separating them keeps the style guide from absorbing content and the rubric from drifting into voice.

Table~\ref{tab:stage1rubric} shows the rubric prompt. Two constraints do
most of the work. The first forces generality: because the recipe is
applied to every recording in the study, the model is instructed to
phrase the setting summary and every cue as conditional recognition
criteria rather than as claims about what happened in the example video.
The second produces the \textsc{recheck\_triggers} field, the terms that
drive the verification pass described in Section~\ref{sec:stage2}.
Table~\ref{tab:stage1style} shows the style prompt, which is constrained
to describe how the examples are written rather than what they say.

The rubric call constrains its own output rather than asking the model
to produce parseable structure. A single JSON schema, shown in
Table~\ref{tab:rubricschema}, is written once and held fixed across
experiments.

\begin{table}[h]
\centering
\small
\begin{tabular}{p{0.95\columnwidth}}
\toprule
\textbf{Prompt for Rubric Induction} \\
\midrule
You are helping a researcher turn their hand-written example video
analyses into a reusable rubric. You are shown sampled still frames
(each labeled with its timestamp) from a representative video, the
researcher's one-line description of what they want analyzed, and one
or more example analyses they wrote by hand.

\medskip
Reverse-engineer the IMPLICIT rubric behind the examples: the recurring
dimensions the researcher judges, the concrete visual cues each
dimension relies on, and the vocabulary and values they use. Read the
setting and context directly from the frames. If the researcher
provides explicit guidance on what matters, treat it as authoritative.

\medskip
CRITICAL --- the recipe is applied to MANY different videos, so it must
describe what to LOOK FOR, not what happened in any one video. Do not
assert that specific events occurred or pin them to timestamps.
\texttt{setting\_summary} describes the STATIC scene and context --- the
place, the kinds of actors typically present, the UI/HUD. Phrase every
cue as CONDITIONAL recognition criteria: ``if X occurs, it looks like
\ldots'', never as a narrative of a particular clip.

\medskip
ALSO produce \texttt{recheck\_triggers}: a short list (typically 4--10)
of the decision-critical entities and events whose presence or absence
most affects the researcher's conclusions and must always be
double-checked --- the things a wrong call about, hallucinated or
missed, would corrupt the analysis. Give each as a few concrete
lowercase terms an observer would actually write, so a later text match
can catch any claim about them. Include the ones whose ABSENCE is itself
a finding. \\
\bottomrule
\end{tabular}
\caption{Prompt used in Stage 1 to induce the analysis rubric.}
\label{tab:stage1rubric}
\end{table}

\begin{table}[h]
\centering
\small
\begin{tabular}{p{0.95\columnwidth}}
\toprule
\textbf{Prompt for Style Induction} \\
\midrule
You are distilling the WRITING STYLE of a researcher's hand-written
video analyses into a concise style guide another writer could follow to
match their voice exactly. Capture: point of view and tense, sentence
rhythm and paragraph structure, how timestamps are woven in,
hedging and uncertainty vocabulary, level of detail, and any required
opening or closing conventions.

\medskip
Output a compact prose style guide (roughly 150--250 words). Do not
summarize the content of the examples; describe HOW they are written. \\
\bottomrule
\end{tabular}
\caption{Prompt used in Stage 1 to distill the researcher's writing
style into a style guide carried into Stage 2 synthesis.}
\label{tab:stage1style}
\end{table}

\begin{table}[h]
\centering
\small
\begin{tabular}{p{0.95\columnwidth}}
\toprule
\textbf{Rubric Output Schema} \\
\midrule
\begin{verbatim}
{
  "goal_restated":       string,
  "setting_summary":     string,
  "dimensions": [
    {
      "name":            string,
      "description":     string,
      "cues":            [string],
      "typical_values":  [string]
    }
  ],
  "timestamp_convention": string,
  "ends_with_overall":    boolean,
  "recheck_triggers":     [string],
  "additionalProperties": [string]
}
\end{verbatim}
\\
\bottomrule
\end{tabular}
\caption{JSON schema constraining the Stage 1 rubric output. The schema
fixes the structure of the recipe; the prompt in
Table~\ref{tab:stage1rubric} determines its content.}
\label{tab:rubricschema}
\end{table}

\subsubsection{Stage 2 Prompts}

Stage 2 makes two kinds of call. The observer sees one short window of
frames at a time plus a carried-forward state summary, and records
factual observations against the rubric; the synthesizer receives the
ordered observations, a parallel audio timeline, and the style guide,
and composes the final analysis. 

The observer prompt (Table~\ref{tab:observer}) is applied together with
the recipe produced in Stage 1, so it includes guards against reporting
what the rubric leads the model to expect rather than what the frames
show. Its output is constrained by the schema in
Table~\ref{tab:obsschema}.
The synthesis prompt
(Table~\ref{tab:synth}) tells the model how to align the frame,
observation, and audio timestamps, and to write the analysis
of the recording.

\begin{table}[h]
\centering
\small
\begin{tabular}{p{0.95\columnwidth}}
\toprule
\textbf{Prompt for the Observer} \\
\midrule
You are an observation module in a video-analysis pipeline. You are
shown a short, contiguous window of sampled still frames (each labeled
with its real timestamp in seconds) and a running-state summary of what
happened before this window. Using the researcher's rubric below, record
compact, factual observations about THIS window only.

\medskip
Rules:

--- The rubric, setting, and guidance tell you what to LOOK FOR --- they
are NOT a description of THIS video, and naming an event or actor there
does NOT mean it occurs here. Never report an expected event or actor
unless it is INDEPENDENTLY VISIBLE in these frames; expectation is not
evidence.

--- Describe only what is visible.

--- Anchor each observation to the timestamps shown. Never invent times.

--- When the subject is off-screen, occluded, or ambiguous, put it in
\texttt{uncertainty\_notes} rather than guessing.

--- The rubric guides what to EMPHASIZE, not the only thing you may
record. The view is first-person. When a frame does not bear on any
dimension, still note briefly what is happening from the subject's point
of view rather than forcing an unrelated label onto it.

--- \texttt{carry\_forward} must be a $\leq$40-word factual state
entailed by THIS window's frames. \\
\bottomrule
\end{tabular}
\caption{Prompt used by the observer model on each frame window.}
\label{tab:observer}
\end{table}

\begin{table}[h]
\centering
\small
\begin{tabular}{p{0.95\columnwidth}}
\toprule
\textbf{Prompt for Synthesis} \\
\midrule
You are the synthesis module. Write the final analysis in the
researcher's voice, following their style guide and output-format spec
exactly. You are given the researcher's goal, setting summary, rubric
dimensions, style guide, uncertainty rules, verbatim example analyses to
match in voice, and ordered per-segment observations. You may also be
given a timestamped audio track.

\medskip
Frame, observation, and audio timestamps all use the SAME clock ---
seconds from the start of the video. Cross-reference them. Audio
timestamps are exact; frame timestamps land on the sampling cadence, so
treat alignment as approximate to within about half a sampling interval.

\medskip
Rules:

--- Base every claim on the observations provided. Do not introduce
unsupported specifics.

--- Account for significant audio events. Quote or paraphrase
and anchor it to its timestamp.

--- Preserve hedging: anything marked low confidence or in an
uncertainty note must be written with hedged language, never as flat
fact.

--- Do not force every moment onto a rubric dimension. When a span does
not bear on any dimension, keep the narrative continuous with a brief
description of what the subject is doing, rather than inventing a rubric
connection or falling silent.

--- Match the researcher's voice, structure, and required opening and
closing conventions.

--- Write ONLY the researcher-voice analysis. Never refer to the
analysis process: do not mention frames, sampling, segments,
observations, confidence scores, or that any reading was re-checked or
corrected. If something was found not to be present, describe it as not
happening. \\
\bottomrule
\end{tabular}
\caption{Prompt used by the synthesis model to compose the final
analysis from observations and audio.}
\label{tab:synth}
\end{table}

\begin{table}[h]
\centering
\small
\begin{tabular}{p{0.95\columnwidth}}
\toprule
\textbf{Per-Window Observation Schema} \\
\midrule
\begin{verbatim}
{
  "time_range": string,
  "observations": [
    {
      "t":          string,
      "claim":      string,
      "confidence": integer (1-5),
      "relevance":  integer (1-5)
    }
  ],
  "salient_moments":   [string],
  "uncertainty_notes": [string],
  "carry_forward":     string
}
\end{verbatim}
\\
\bottomrule
\end{tabular}
\caption{JSON schema constraining the observer's output for each frame
window. Every observation must be timestamped, atomic, and scored for
both confidence and rubric relevance.}
\label{tab:obsschema}
\end{table}

\subsubsection{Stage 3 Prompt}

The Stage 3 prompt is given in Section~\ref{sec:stage3}.

\subsection{Coding Prompts}

 The coding call applies the nine-field codebook to a single recording,
taking as input the codebook itself, the analysis produced in Stage 2,
and grounding keyframes. The prompt (Table~\ref{tab:coding}) is short
because the codebook carries most of the specification: each field's
allowed values and decision rules are supplied with the codebook rather
than restated here.

\begin{table}[h]
\centering
\small
\begin{tabular}{p{0.95\columnwidth}}
\toprule
\textbf{Prompt for Codebook Coding} \\
\midrule
You are a behavioral coder applying a FIXED codebook to ONE first-person
active-shooter simulation video (the camera is the player's eyes). You
are given the codebook, a written analysis of the video, and grounding
keyframes.

\medskip
For EACH field, choose EXACTLY ONE value from that field's allowed set
by applying its decision rules, and give a brief reasoning (1--3
sentences) grounded in the analysis and the frames. Respect dependencies.

\medskip
When the record genuinely does not allow a determination, use
``uncertain''. Do NOT invent events --- code only what the analysis and
frames actually support. Output JSON only. \\
\bottomrule
\end{tabular}
\caption{Prompt used to apply the behavioral codebook to a single
recording. Field definitions, allowed values, and decision rules are
supplied with the codebook (Table~\ref{tab:codebook}).}
\label{tab:coding}
\end{table}

\section{Study Statistics}\label{sec:runstats}

Table~\ref{tab:corpus} summarizes what running the pipeline through 50 videos involved. The
recordings are short, averaging 46.9 seconds, and sampling at 4\,Hz yields 188
frames on average, of which motion-adaptive retention keeps 140 and divides
them into roughly 24 observer windows. Cost is dominated by the single
synthesis call per video: the audio timeline accounts for 0.7\% of the per-recording
total, and the observer calls run locally at no per-token cost. The variation in cost across
recordings is small, because the synthesis call sees
text and four keyframes per video. Analysis time scales
with the number of observer windows rather than with recording length, at a
mean of 215 seconds per recording.

\begin{table}[t]
\caption{Statistics for analyzing the 50 recordings. Frame counts
and windows reflect 4\,Hz sampling with motion-adaptive retention; costs are
API charges, with observer calls excluded as they run on local hardware.}
\label{tab:corpus}
\begin{tabular}{lrrrrr}
\toprule
 & mean & median & min & max & sd \\
\midrule
\multicolumn{6}{l}{\textit{Recording and processing}} \\
Duration (s)        & 46.9    & 45.4    & 20.5   & 76.8    & 19.5 \\
Frames sampled      & 188     & 182     & 82     & 307     & 78 \\
Frames retained     & 140     & 134     & 72     & 244     & 49 \\
Observer windows    & 23.8    & 22.5    & 12     & 41      & 8.2 \\
Image tokens        & 246,077 & 219,490 & 74,000 & 452,000 & 96,094 \\
\addlinespace
\multicolumn{6}{l}{\textit{Cost (USD)}} \\
Synthesis (Claude Opus 4.8)     & 0.1178 & 0.1149 & 0.0848 & 0.1583 & 0.0196 \\
Audio (Gemini 3.1 Flash Lite)   & 0.0008 & 0.0008 & 0.0005 & 0.0013 & 0.0002 \\
Total per recording             & 0.1186 & 0.1158 & 0.0855 & 0.1589 & 0.0196 \\
\addlinespace
\multicolumn{6}{l}{\textit{Time}} \\
Analysis (s)   & 215     & 206     & 135    & 332     & 56 \\
\bottomrule
\end{tabular}
\end{table}

\end{document}